\documentclass[10pt,twocolumn,letterpaper]{article}

\usepackage[pagenumbers]{cvpr}

\usepackage{cuted}

\usepackage{currfile}

\usepackage{caption}

\usepackage{comment}
\usepackage{booktabs}
\usepackage{xcolor}
\usepackage{colortbl}
\usepackage{algorithm}
\usepackage{algpseudocode}
\usepackage{subcaption}
\usepackage{tikz}
\usetikzlibrary{arrows.meta}

\definecolor{yellowrow}{HTML}{FFF3CD}

\definecolor{cvprblue}{rgb}{0.21,0.49,0.74}
\usepackage[pagebackref,breaklinks,colorlinks,allcolors=cvprblue]{hyperref}
\usepackage{orcidlink}

\title{What Really Matters in Zero-Shot Image Captioning?}

\author{
Giacomo Pacini$^{1,2}$\orcidlink{0009-0007-7745-4456} \quad
Fabio Carrara$^{1}$\orcidlink{0000-0001-5014-5089} \quad
Nicola Messina$^{1}$\orcidlink{0000-0003-3011-2487} \\
Nicola Tonellotto$^{1,2}$\orcidlink{0000-0002-7427-1001} \quad
Giuseppe Amato$^{1}$\orcidlink{0000-0003-0171-4315} \quad
Fabrizio Falchi$^{1}$\orcidlink{0000-0001-6258-5313}\\[0.5em]
$^{1}$CNR-ISTI, Pisa, Italy \qquad $^{2}$University of Pisa, Pisa, Italy\\
{\tt\small \{giacomo.pacini, fabio.carrara, nicola.messina,}\\
{\tt\small nicola.tonellotto, giuseppe.amato, fabrizio.falchi\}@isti.cnr.it}
}

\begin{document}
\maketitle

\begin{figure*}[t]
    \centering
    \includegraphics[width=\textwidth]{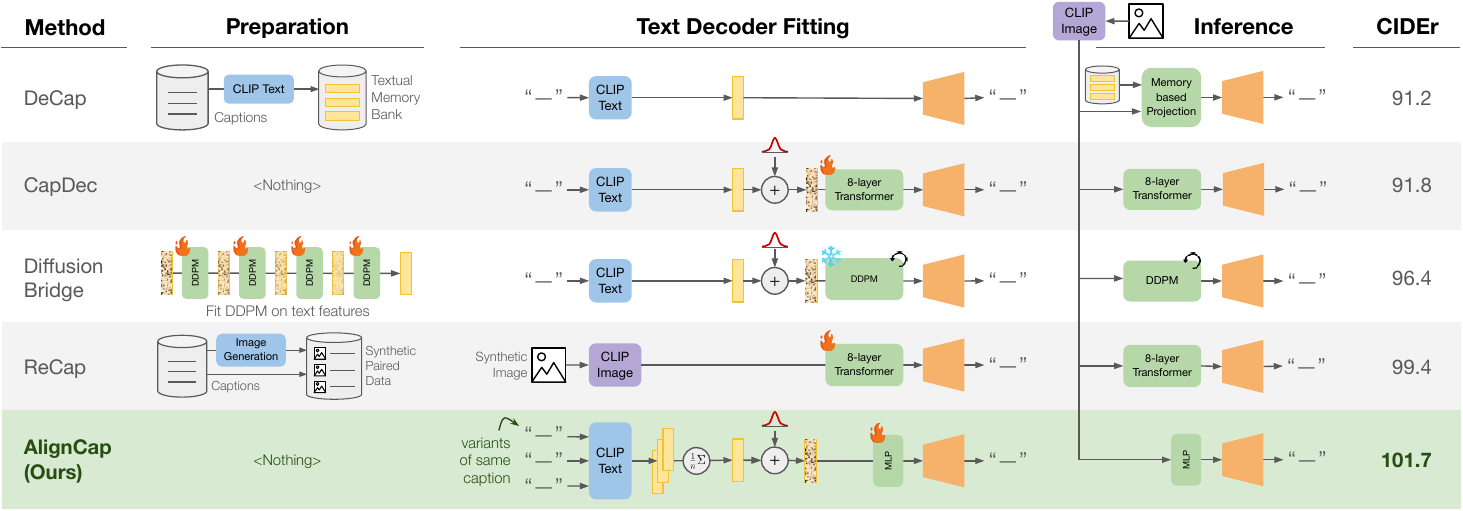}
    \caption{\textbf{Identifying the key ingredients for effective zero-shot image captioning.}
    AlignCap isolates two ingredients---averaged multi-caption representations and Gaussian feature denoising---that enable strong performance with a simple architecture.
    Compared with existing state-of-the-art approaches relying on textual memory banks, deep transformer mappers, iterative diffusion, or synthetic image generation, the simplified design of AlignCap achieves 101.7 CIDEr on the MS-COCO Karpathy test split with joint training.}
    \label{fig:overview}
    \label{fig:teaser}
\end{figure*}

\begin{abstract}
We study the task of generating image captions from visual features without training on paired images, known as zero-shot or text-only captioning.
Because contrastive models such as CLIP place visual and textual representations into distinct subspaces (the \textit{modality gap}), text decoders trained purely on text cannot directly ingest visual features from the same contrastive space. 
To overcome this gap, existing methods rely on complex machinery, including external text memory banks, synthetic image generation, or iterative latent diffusion models. 
In this paper, we conduct a systematic empirical dissection to isolate the core ingredients sufficient for effective zero-shot captioning. 
We show that strong cross-modal alignment can be achieved without generative diffusion or visual inversions. 
Instead, two simple ingredients are sufficient: 
(1) training on averaged multi-caption representations, which filters out incidental syntactic variance and isolates shared visual semantics; and 
(2) denoising corrupted text representations with isotropic Gaussian noise, which enables the mapper to bridge the modality gap. 
Our minimalist framework, AlignCap, achieves state-of-the-art results among memory-free zero-shot methods on the MS-COCO Karpathy benchmark, reaching 101.7 CIDEr with a single-step joint training run (and 104.1 CIDEr with sequential adaptation) while operating in a single forward pass without the latency of iterative diffusion sampling.
Code and project page: \url{https://paciosoft.com/AlignCap/}.

\end{abstract}

\section{Introduction}
\label{sec:intro}

Contrastive vision-language models~\cite{jia2021scaling, naeem2024silc, tschannen2025siglip2}, such as CLIP~\cite{radford2021learning}, align visual and textual representations in a shared embedding space.
This alignment makes it possible to generate image captions without training the captioning model on paired images and captions, a setting known as \emph{zero-shot} or \emph{text-only image captioning}~\cite{li2023decap, nukrai2022text, lee2025diffusionbridge, gu2023can}.
In this setting, a decoder learns to generate captions from text representations and is applied to visual representations at inference.
However, despite their alignment, visual and textual embeddings occupy distinct regions of the shared space, a phenomenon known as the \emph{modality gap}~\cite{liang2022mind, zhang2024connect, magistri2026isoclip}.
Consequently, a decoder trained exclusively on text representations encounters a distribution shift when presented with visual features, often producing less accurate captions~\cite{wang2024text, lee2025diffusionbridge}.

To bridge this gap without paired image-caption supervision, existing methods rely on a range of mechanisms: text memory banks (DeCap~\cite{li2023decap}, IFCap~\cite{lee2024ifcap}), latent diffusion (Diffusion Bridge~\cite{lee2025diffusionbridge}), and synthetic image generation (ReCap~\cite{liu2026entity}).
While these approaches improve captioning performance, they introduce additional storage or computational costs and make it difficult to disentangle which components are necessary for cross-modal alignment.

In this work, we take a step back to address a fundamental question: 
\emph{What are the key ingredients for effective zero-shot image captioning?} 
Through a systematic empirical dissection, we find that effective alignment can be achieved with two simple ingredients:
\begin{enumerate*}[label=(\roman*)]
    \item \emph{Averaging} representations of captions describing the same scene reduces the influence of individual phrasing, yielding a representation that emphasizes their shared semantic content.
    \item \emph{Denoising} text representations corrupted with isotropic Gaussian noise trains a projector to recover clean text features from inputs outside the text distribution, enabling transfer to visual representations.
\end{enumerate*}

These ideas have been explored in prior work, through multiple descriptions of the same scene~\cite{gu2023can} and learning from noisy text representations~\cite{nukrai2022text, gu2023can, lee2025diffusionbridge}.
However, their effects are often intertwined with architectural and methodological choices such as complex mapping networks and iterative diffusion.
By disentangling these components, we show that strong alignment can be achieved without much of this additional machinery.

Together, these ingredients create a simple recipe that enables a simple feed-forward projector to align visual features in a single forward pass, without iterative diffusion sampling or an external memory.
Our experiments also show that a projector trained to denoise text embeddings matches one trained with visual proxies obtained through inversion (OVI~\cite{mistretta2025cross}), without the cost of generating those proxies.
Our framework, \emph{AlignCap}, achieves \textbf{101.7 CIDEr} on the MS-COCO~\cite{lin2014microsoft} Karpathy test split with a single-step joint training run and \textbf{104.1 CIDEr} with sequential adaptation, establishing a new state of the art among memory-free methods.

Our core contributions are:
\begin{itemize}
    \item We identify averaged text representations and feature denoising as key ingredients for zero-shot captioning, and show that a text-only denoising projector matches its inversion-based counterpart.
    \item We set a new state of the art among memory-free methods with a simple feed-forward projector, evaluated across settings commonly used in prior work. On MS-COCO, we reach 88.8 CIDEr with a frozen text decoder, 101.7 CIDEr when the projector and decoder are adapted together, and 104.1 CIDEr when the decoder is adapted after projector training.
\end{itemize}

\section{Related Work}
\label{sec:related_work}

\paragraph{The Modality Gap in Vision-Language Spaces}
Contrastive vision-language pre-training models such as CLIP~\cite{radford2021learning}, SigLIP~\cite{tschannen2025siglip2}, and BLIP~\cite{li2022blip, li2023blip} project visual and textual representations into a shared latent space $\mathbb{S}^{D-1}$. 
Despite optimizing cross-modal cosine similarity, empirical and theoretical analyses~\cite{liang2022mind, zhang2024connect} demonstrate that visual and textual features occupy two distinct, narrow conical supports on the unit hypersphere. 
Liang et al.~\cite{liang2022mind} analyzed the geometric origin of this \emph{modality gap}, attributing it to the temperature parameter in the InfoNCE objective, weight initialization bias, and cone effect geometry. 
Subsequent works have further explored its structure: Zhang et al.~\cite{zhang2024connect} examined how shared intra-modal covariance structures impact cross-modal transfer, while Magistri et al.~\cite{magistri2026isoclip} investigated geometric anisotropy in retrieval spaces. 
While relative intra-modal rankings are preserved for cross-modal retrieval, this gap poses a severe obstacle for generative tasks: an autoregressive text decoder trained strictly on text representations suffers from acute distribution shift when presented with visual vectors at test time, inducing hallucinations and syntactic breakdown.

\paragraph{Zero-Shot or Text-Only Captioning}
While supervised image captioning relies on paired image-caption corpora~\cite{lin2014microsoft, young2014flickr30k, cornia2019show}, recent works investigate image captioning without paired visual training to eliminate the expense of dataset curation---a setting commonly referred to as \emph{zero-shot} or \emph{text-only captioning}. 
In this paradigm, an autoregressive text decoder is trained exclusively on unpaired text corpora, conditioning on a pre-trained contrastive space (e.g., CLIP) without observing image pixels. The challenge is therefore bridging the latent modality gap between the pre-trained visual embeddings and the text-trained decoder. \citet{Bianchi2026onepatch} recently demonstrated that the zero-shot paradigm can also be extended to solve localized captioning tasks in a unified framework.

\paragraph{Inference-time guidance.}
Early methods such as ZeroCap~\cite{tewel2022zerocap} and MAGIC~\cite{su2022language} freeze off-the-shelf language models (e.g., GPT-2~\cite{radford2019language}) and steer decoding on-the-fly via gradient updates against CLIP visual embeddings, with subsequent variants incorporating memory banks or entropy regularization (e.g., MeaCap~\cite{zeng2024meacap}, EntroCap~\cite{yan2025entrocap}). 
However, requiring backpropagation through the text encoder at every autoregressive token introduces prohibitive inference latency and tends to compromise linguistic fluency.

\paragraph{Prefix calibration and noise modeling.}
To maintain fast single-pass decoding, prefix-mapping approaches adapt the representation space prior to generation. In prefix conditioning, a compact mapper converts a pre-trained multimodal embedding into continuous prefix tokens that condition the text decoder's causal self-attention, generating captions in a single forward pass.
CapDec~\cite{nukrai2022text} and CLOSE~\cite{gu2023can} inject isotropic Gaussian noise into training text embeddings, assuming that visual features fall within an isotropic perturbation envelope around text latents. 
TIPCap~\cite{wang2024text} models this discrepancy with a parameterized multivariate Gaussian shift. 

\paragraph{Retrieval-augmented memory banks vs. prefix conditioning.}
Methods such as DeCap~\cite{li2023decap} and IFCap~\cite{lee2024ifcap} operate in a retrieval-augmented generation (RAG) setting~\cite{lewis2020retrieval} rather than learning a direct prefix mapping. 
During training, they store a non-parametric database containing hundreds of thousands of pre-computed text embeddings from the training corpus. 
At test time, an input image queries this memory bank via dense $k$-nearest neighbors ($k\text{NN}$) search to retrieve textual prompts or cross-attention context for the decoder. 
While effective, this requires storing the training corpus in memory and incurs $O(M \cdot D)$ retrieval search latency per image at inference. 
In contrast, parametric prefix conditioning (e.g., ClipCap~\cite{mokady2021clipcap}, CapDec~\cite{nukrai2022text}, and AlignCap) maps representations directly via a compact feed-forward network, running in $O(1)$ constant time and memory with zero external storage.

\paragraph{Generative diffusion and image synthesis.}
Recently, generative approaches have established state-of-the-art results using diffusion pipelines. 
ReCap~\cite{liu2026entity} synthesizes artificial images from text captions using pre-trained text-to-image diffusion models~\cite{rombach2022high}, but incurs substantial offline compute costs and risks introducing generative visual artifacts. 
Diffusion Bridge~\cite{lee2025diffusionbridge} avoids pixel synthesis by training a latent DDPM over text embeddings, initiating reverse diffusion from visual embeddings at an intermediate timestep to transport features into the text distribution. 
However, diffusion bridge models require multi-step iterative reverse sampling (e.g., hundreds of reverse steps per image) at inference time. 
In contrast, our feed-forward AlignCap framework demonstrates that simple averaged text representations and feature denoising outperform these complex generative approaches in a single forward pass, eliminating iterative sampling latency without requiring synthetic image generation.

\paragraph{Cross-Modal Inversion vs. Pure-Text Denoising.}
Inversion methods, such as Optimized Textual Inversion (OTI)~\cite{baldrati2023zero} and Optimized Visual Inversion (OVI)~\cite{mistretta2025cross}, use gradient descent to optimize continuous pseudo-tokens in prompt templates or visual tokenizers to traverse the modality divide for retrieval tasks. 
While OVI can synthesize visual proxy features directly from text descriptions, our systematic findings reveal that expensive optimization-based inversion confers no empirical advantage over direct, pure-text manifold denoising with Gaussian noise. 
This establishes that cross-modal alignment can be effectively achieved without running optimization cycles through the visual backbone.

\section{Methodology}
\label{sec:method}

We study image captioning without training the captioning model on paired images and captions.
We assume a pre-trained contrastive model such as CLIP~\cite{radford2021learning}, with frozen image and text encoders $E_V$ and $E_T$ mapping inputs to the unit hypersphere $\mathbb{S}^{D-1}$.
Building on existing approaches to text-only captioning~\cite{li2023decap, nukrai2022text, gu2023can}, our framework, \emph{AlignCap}, combines a text-trained decoder with a lightweight projector.
It provides a setting to investigate which design choices matter for cross-modal alignment.
We first describe the pipeline, then discuss the two key ingredients identified: averaging text representations and denoising them.

\subsection{Pipeline}
\label{subsec:pipeline}

Following prefix-conditioned captioning methods~\cite{mokady2021clipcap, li2023decap, nukrai2022text, gu2023can, zeng2024meacap, lee2025diffusionbridge}, we train a decoder to generate text from CLIP text representations and use it with image representations at inference.
Our pipeline consists of a modality projector, a prefix projection, and an autoregressive text decoder (Figure~\ref{fig:teaser}).
The projector maps representations in the contrastive space to features suitable for the decoder; the prefix projection converts them into a continuous prompt in the decoder's token space.
DeCap~\cite{li2023decap} uses a support memory of text embeddings to project image features at inference, while Diffusion Bridge~\cite{lee2025diffusionbridge} uses a learned diffusion model.
We use a feed-forward projector, allowing us to study alignment without a memory bank or iterative sampling.

\paragraph{Projector training.}
\label{subsec:projector_arch}
Let $t$ be a clean text representation and $\tilde{t}$ a corrupted version of it.
We train a projector $\mathcal{P}_\theta$ to recover $t$ from $\tilde{t}$ using a cosine distance loss
\begin{equation}
    \mathcal{L}_{\text{proj}}(\theta) = 1 - \cos\left(\mathcal{P}_\theta(\tilde{t}), t\right) \,.
    \label{eq:cosine_loss}
\end{equation}
The projector is a lightweight feed-forward network; our default is a residual MLP.
Both its inputs and targets are derived directly from text.
Visual proxies can also be generated from text using inversion of a pre-trained visual encoder~\cite{mistretta2025cross}, but this requires a separate optimization for each training representation.
Our projector avoids this offline cost.
We describe how we construct and corrupt the text representations in Section~\ref{subsec:ingredients}.

\paragraph{Text decoder.}
\label{subsec:decoder_protocol}
Following prefix-conditioned captioning methods~\cite{mokady2021clipcap, li2023decap}, we use a linear layer to map a contrastive-space representation $e$ to a continuous prefix token
\begin{equation}
    \mathbf{p} = \mathbf{W}_{\text{prefix}} e + \mathbf{b}_{\text{prefix}} \,.
    \label{eq:prefix_projection}
\end{equation}
The prefix is prepended to the caption tokens and conditions an autoregressive decoder.
For pre-training, $e$ is a text representation and the decoder and prefix projection are trained to generate its caption using the language modeling loss
\begin{equation}
    \mathcal{L}_{\text{LM}} = -\sum_{j=1}^T \log P(w_j \mid w_{<j}, \mathbf{p})\,,
    \label{eq:causal_lm_loss}
\end{equation}
where $w_1, \ldots, w_T$ are the caption tokens.
As in DeCap~\cite{li2023decap}, we can keep the text-trained decoder and prefix projection fixed while addressing the modality gap; this lets us evaluate the projector independently.
Other approaches, including CapDec~\cite{nukrai2022text} and CLOSE~\cite{gu2023can}, train the decoder and prefix mapping on noise-augmented text representations.
For comparison with methods that train the decoder under such perturbations, we also adapt our decoder using projected text representations, either jointly with projector training or after training the projector.
This adaptation does not require images; implementation details are in Section~\ref{subsec:exp_setup}.

\paragraph{Inference.}
For an image $I$, we obtain its visual representation $v = E_V(I)$ and project it as $\hat{t} = \mathcal{P}_\theta(v)$.
The prefix projection maps $\hat{t}$ to a prompt, from which the decoder generates a caption autoregressively.
The projector is applied once per image, without memory retrieval, iterative diffusion, or per-image optimization as in textual inversion~\cite{baldrati2023zero}.

\subsection{Averaging and Denoising Text Representations}
\label{subsec:ingredients}

Prior work has used both multiple descriptions of the same scene~\cite{gu2023can} and noise perturbations~\cite{nukrai2022text, gu2023can} for text-only captioning, alongside different mechanisms for addressing the modality gap.
By comparing these choices in a shared experimental setting, we find that two ingredients are particularly important for our projector: the text representation used as its target and the noise applied to its input.
We describe them below and evaluate their effects in Section~\ref{subsec:dissecting_recipe}.

\paragraph{Averaging.}
\label{subsec:consensus_centroid}
A single caption describes a scene through a particular choice of words and may omit details present in other descriptions.
To obtain a representation that emphasizes shared content rather than individual phrasing, we average the embeddings of $k$ captions $\{c_1,\ldots,c_k\}$ describing the same scene and normalize the result:
\begin{equation}
    \bar{t} = \frac{\sum_{j=1}^k E_T(c_j)}{\left\| \sum_{j=1}^k E_T(c_j) \right\|_2} \,.
    \label{eq:centroid}
\end{equation}
We use this average as the clean target $t$ in Eq.~\ref{eq:cosine_loss}; for $k=1$, it reduces to a single caption embedding.
Multiple descriptions per scene are available in common caption datasets, including MS-COCO~\cite{chen2015microsoft} and Flickr30k~\cite{young2014flickr30k}.
Their text and scene-level groupings can be used without accessing the associated images: CLOSE~\cite{gu2023can} uses different captions of the same scene as input and target, while CapDec~\cite{nukrai2022text} uses the spread of same-scene captions to estimate a noise scale.
We use the grouped captions to construct an averaged representation.
When only one description is available, an LLM could be employed to generate alternative phrasings, a technique already used for text-only captioning~\cite{gu2023can}; however, in our experiments, we mainly employ the available reference captions, leaving further studies about how to augment single caption datasets in the Supplementary Material.

\paragraph{Denoising.}
\label{subsec:noise_bridging}
Another ingredient which we find being of primary importance is learning to denoise.
Strong existing methods already involve recovering useful information from noisy representations, although this is coupled with other objectives and architectural choices.
CapDec~\cite{nukrai2022text} learns to recover captions from noisy text embeddings to improve transfer to out-of-distribution visual representations, using a transformer-based prefix mapper.
Diffusion Bridge~\cite{lee2025diffusionbridge} learns to remove noise from text representations, but uses that denoising model in an iterative diffusion process to align visual features.
We hypothesize that learning to recover clean information from noisy inputs is central to their performance, and that neither a large mapper nor iterative diffusion is necessary for effective alignment.
To test this, we train a lightweight projector with an explicit denoising objective.
Without noise, the projector could simply learn an identity mapping, leaving it unprepared for visual inputs.
We add isotropic Gaussian noise to the averaged text representation and normalize the result:
\begin{equation}
    \tilde{t} = \frac{\bar{t} + \epsilon}{\|\bar{t} + \epsilon\|_2},
    \qquad \epsilon \sim \mathcal{N}(0, \sigma^2 \mathbf{I}) \,.
    \label{eq:noise_injection}
\end{equation}
The projector learns to recover the clean representation $\bar{t}$ from $\tilde{t}$ using Eq.~\ref{eq:cosine_loss}.
This exposes the projector to representations beyond the clean text features and encourages it to map them toward the text distribution.
Our experiments show that, together with averaging, this objective yields effective alignment in a single projection step, without iterative diffusion or visual proxies.
We study the effect of the noise scale in Section~\ref{subsec:tradeoff_analysis}.

\section{Experiments}
\label{sec:experiments}

Our experiments address two core questions: (i) \textit{which components are essential for effective vision--text alignment?} and (ii) \textit{how does the resulting approach AlignCap compare with state-of-the-art zero-shot captioning methods?}

After giving the overall experimental setup in Section~\ref{subsec:exp_setup}, we first isolate the contributions of the alignment components, showing that simply denoising text centroids provides an effective alternative to more expensive approaches like visual inversion and iterative diffusion (Section~\ref{subsec:dissecting_recipe}). We then evaluate AlignCap against existing zero-shot captioning methods, also testing its generalization capabilities through cross-domain performance analysis (Section~\ref{subsec:sota_comparison}). 

\subsection{Experimental Setup}
\label{subsec:exp_setup}

\paragraph{Dataset and benchmark protocol.}
We evaluate on the standard MS-COCO dataset~\cite{lin2014microsoft, chen2015microsoft} using the Karpathy split~\cite{karpathy2015deep} (113,287 training images, 5,000 validation images, and 5,000 test images), where each image is accompanied by 5 human-annotated captions. 
Following the zero-shot image captioning setting, our models access exclusively the text captions during training; no paired image-text instances or visual features are observed prior to evaluation.

\paragraph{Architecture and implementation details.}
We use the frozen CLIP ViT-B/32~\cite{radford2021learning} ($D = 512$) as the multimodal backbone. 
Our default modality projector is a 2-block Residual MLP $\mathcal{P}_\theta$ with hidden dimension 2048, LayerNorm, and Dropout.
Following prior literature~\cite{li2023decap}, our default text decoder is a 4-layer, 4-attention-head GPT-2 model ($d_{\text{dec}}=768$, $\sim 67.7$M parameters), conditioned on a single prefix prompt token via a linear layer $\mathbf{W}_{\text{prefix}} \in \mathbb{R}^{768 \times 512}$. We use the publicly released DeCap~\cite{li2023decap} text-only pre-trained checkpoint (trained on MS-COCO captions with the standard language-modeling loss on CLIP text embeddings). It is kept frozen in the component study, and all frozen-decoder comparisons use this same decoder.
The projector is trained with AdamW~\cite{loshchilov2018decoupled} for 150 epochs with a learning rate of $5 \times 10^{-4}$, weight decay of $1 \times 10^{-4}$, and batch size 128.

\paragraph{Training and evaluation protocols.}
For the component study, we train only $\mathcal{P}_\theta$ using the cosine-distance objective, keeping the pre-trained text decoder and prefix projection frozen. For state-of-the-art comparisons, we additionally adapt the decoder through LoRA ($r=16$, $\alpha=32$), training approximately $0.8\%$ additional parameters while keeping its backbone weights frozen. Adaptation uses a learning rate of $5\times10^{-5}$ and prefix noise $\sigma_{\mathrm{dec}}=0.08$. During decoder adaptation, each scene centroid is paired with all $5$ of its reference captions as independent training pairs across shuffled minibatches, exposing the model to diverse linguistic formulations for the same visual semantic anchor (further details are in Supplementary Material).

\paragraph{Evaluation metrics.}
Caption quality is evaluated via standard language generation metrics: BLEU@4 (B@4)~\cite{papineni2002bleu}, METEOR (M)~\cite{banerjee2005meteor}, ROUGE-L (R-L)~\cite{lin2004rouge}, CIDEr (C)~\cite{vedantam2015cider}, and SPICE (S)~\cite{anderson2016spice}. All generation metrics are computed using Beam Search ($b=5$, length penalty 0.8) following the literature.

\subsection{Finding the Essential Recipe}
\label{subsec:dissecting_recipe}
To determine what components are strictly required for cross-modal alignment in the zero-shot setting, Table~\ref{tab:factorial_ablation} systematically evaluates four distinct input-target configurations (tagged in the table with \textcircled{\textbf{\scriptsize A}}, \textcircled{\textbf{\scriptsize B}}, \textcircled{\textbf{\scriptsize C}}, and \textcircled{\textbf{\scriptsize D}}). Within this study, we employ a completely frozen text decoder for isolating the contribution of the domain gap mitigation approach over the decoding stage.
In the following, we discuss the performance obtained by these configurations.

\paragraph{\textcircled{\textbf{\scriptsize A}} Unprojected and inversion baselines.}
We first evaluate two baseline approaches using different cross-modal bridging strategies.
The first baseline uses no projection: feeding raw visual embeddings directly to the text decoder (\textit{Direct Visual}, $V_{\text{actual}}$) yields a catastrophic \textbf{19.8 CIDEr}.
The second baseline employs \emph{Optimized Textual Inversion (OTI)}~\cite{baldrati2023zero}, a method that optimizes continuous pseudo-tokens for each test image via gradient descent through the CLIP text encoder, allowing text-based retrieval of visual content. 
We implement this by creating a textual pseudo-token for each image at test time and feeding it directly to the decoder (\textit{Raw OTI}, $T_{\text{rec\_actual}}$), which yields only \textbf{22.6 CIDEr}.
Both approaches demonstrate that raw visual vectors and test-time inverted tokens are fundamentally ineffective at bridging the domain gap.
Their projected features remain trapped in the visual cone on $\mathbb{S}^{D-1}$, presenting the text decoder with completely out-of-distribution inputs.

\paragraph{\textcircled{\textbf{\scriptsize B}} Diffusion bridge with frozen text decoder.}
We next evaluate Diffusion Bridge~\cite{lee2025diffusionbridge}, a diffusion-based approach that uses a learned diffusion model over text embeddings to transport visual features toward the text distribution via reverse sampling.
Passing visual features through Diffusion Bridge into the frozen clean text decoder achieves only \textbf{59.4 CIDEr}.
However, Diffusion Bridge was designed assuming the downstream text decoder would be fine-tuned with matching diffusion noise during training to absorb sampling errors. When used with a frozen, unadapted decoder, the transported features remain misaligned with clean text representations, and the method requires costly multi-step iterative sampling at inference.

\paragraph{\textcircled{\textbf{\scriptsize C}} OVI-guided projector with noise and averaged representation.}
We also evaluate an approach leveraging Optimized Visual Inversion (OVI)~\cite{mistretta2025cross}, a technique that uses gradient descent through the CLIP image encoder to synthesize synthetic visual proxy features directly from text descriptions.
A projector is then trained to map these OVI-generated visual proxies back to textual representations.
Two design choices substantially impact performance: (i) noise injection during training, and (ii) using averaged text representations as targets instead of individual captions.
Starting with no noise ($\sigma = 0.00$), mapping to individual captions yields only \textbf{22.0 CIDEr}; switching to averaged representations boosts this to \textbf{36.8 CIDEr}.
Adding Gaussian noise ($\sigma = 0.08$) to averaged representations then surges performance to \textbf{89.1 CIDEr}, showing that both noise and averaging are critical for bridging the modality gap.

\begin{table}[t]
\centering
\caption{\textbf{Projection techniques with a frozen decoder} on the MS-COCO test split using greedy decoding ($b=1$), following DeCap~\cite{li2023decap}. Perturbed models use $\sigma = 0.08$.}
\label{tab:factorial_ablation}
\resizebox{\columnwidth}{!}{%
\renewcommand{\arraystretch}{1.12}
\begin{tabular}{@{}lrrrr@{}}
\toprule
\textbf{Configuration} & \textbf{B@4} & \textbf{METEOR} & \textbf{CIDEr} & \textbf{SPICE}\\
\midrule
\rowcolor{gray!15}
\multicolumn{5}{l}{\textcircled{\textbf{\scriptsize A}}\enspace\textit{Unprojected / inversion baselines}} \\
Direct visual $V_{\text{actual}}$ (no projector) & 5.2 & 14.0 & 19.8 & 8.2\\
Raw OTI token $T_{\text{rec\_actual}}$ & 4.6 & 14.0 & 22.6 & 8.5\\
\midrule
\rowcolor{gray!15}
\multicolumn{5}{l}{\textcircled{\textbf{\scriptsize B}}\enspace\textit{Iterative diffusion bridge}} \\
Diffusion Bridge ($M{=}600$)~\cite{lee2025diffusionbridge}, target $T_1$ & 15.9 & 22.6 & 59.4 & 17.3\\
\midrule
\rowcolor{gray!15}
\multicolumn{5}{l}{\textcircled{\textbf{\scriptsize C}}\enspace\textit{OVI-guided projector}} \\
OVI proxy $V_{\text{rec}}$ ($\sigma{=}0.00$), target $T_1$ & 6.0 & 17.6 & 22.0 & 12.1\\
OVI proxy $V_{\text{rec}}$ ($\sigma{=}0.00$), target $T_{\text{centr}}$ & 8.9 & 19.5 & 36.8 & 13.9\\
OVI proxy $V_{\text{rec}}+\epsilon$ ($\sigma{=}0.08$), target $T_{\text{centr}}$ & 24.4 & 25.1 & 89.1 & 18.9\\
\midrule
\rowcolor{gray!15}
\multicolumn{5}{l}{\textcircled{\textbf{\scriptsize D}}\enspace\textit{Pure-text denoising autoencoder (no OVI)}} \\
Text $T_1+\epsilon\to T_1$ & 18.3 & 24.0 & 71.6 & 18.3\\
\rowcolor{gray!8}
\textbf{Text $T_{\text{centr}}+\epsilon\to T_{\text{centr}}$} & 23.8 & 25.1 & 88.8 & 18.8\\
\bottomrule
\end{tabular}%
}
\end{table}

\paragraph{\textcircled{\textbf{\scriptsize D}} Pure-text denoising approach.}
Instead of using visual inversion, we finally try training a lightweight projector as a simple denoising model on the text manifold: given noisy text embeddings perturbed with Gaussian noise ($T + \epsilon$), it learns to predict clean text representations ($T$).
This pure-text approach requires no visual proxies, only paired noisy and clean text embeddings.
Using individual captions ($T_1 + \epsilon \to T_1$) yields $71.6$ CIDEr; using averaged representations ($T_{\text{centr}} + \epsilon \to T_{\text{centr}}$) achieves \textbf{88.8 CIDEr}.
Crucially, these results are perfectly comparable with the ones obtained by the OVI-guided projector ($89.1$ CIDEr, $\pm 0.3$ points difference), demonstrating that visual proxy generation via OVI adds unnecessary complexity.

\begin{table*}[t]
\centering
\small
\caption{\textbf{State-of-the-Art and Cross-Domain Comparison.}
Rows in gray text denote retrieval-augmented methods (DeCap, MeaCap, IFCap).
Best results among memory-free methods are shown in \textbf{bold}.
For Diffusion Bridge, we report their published results ($96.4$ CIDEr;
our reproduction using their public code yields $94.1$ CIDEr, which
improves to $96.6$ when retrained with our averaged text representations).
The two AlignCap variants use the same 4-layer GPT-2 decoder adopted
from DeCap~\cite{li2023decap}, although they differ in their training protocol.}
\label{tab:sota_comparison}
\resizebox{\textwidth}{!}{%
\setlength{\tabcolsep}{4.5pt}
\begin{tabular}{l c c c c c c c c c c c}
\toprule
& & & \multicolumn{5}{c}{\textbf{In-Domain (MS-COCO Karpathy Test)}}
& \multicolumn{4}{c}{\textbf{Cross-Domain (MS-COCO $\to$ Flickr30k)}} \\
\cmidrule(lr){4-8} \cmidrule(lr){9-12}
\textbf{Method} & \textbf{Venue} & \textbf{Modality}
& \textbf{B@4} & \textbf{METEOR} & \textbf{ROUGE-L}
& \textbf{CIDEr} & \textbf{SPICE}
& \textbf{B@4} & \textbf{METEOR} & \textbf{CIDEr} & \textbf{SPICE} \\
\midrule
\multicolumn{12}{l}{\textit{Retrieval-Augmented Memory Bank Methods (External Corpus)}} \\
\color{gray} DeCap~\cite{li2023decap}
& \color{gray} ICLR '23
& \color{gray} Text (Memory Bank)
& \color{gray} 24.7 & \color{gray} 25.0 & \color{gray} --
& \color{gray} 91.2 & \color{gray} 18.7
& \color{gray} 16.3 & \color{gray} 17.9
& \color{gray} 35.7 & \color{gray} 11.1 \\
\color{gray} MeaCap$_{\text{InvLM}}$~\cite{zeng2024meacap}
& \color{gray} CVPR '24
& \color{gray} Text (Memory Bank)
& \color{gray} 27.2 & \color{gray} 25.3 & \color{gray} --
& \color{gray} 95.4 & \color{gray} 19.0
& \color{gray} 18.5 & \color{gray} 19.5
& \color{gray} 43.9 & \color{gray} 12.8 \\
\color{gray} IFCap~\cite{lee2024ifcap}
& \color{gray} EMNLP '24
& \color{gray} Text (Memory Bank)
& \color{gray} 30.8 & \color{gray} 26.7 & \color{gray} --
& \color{gray} 108.0 & \color{gray} 20.3
& \color{gray} 17.8 & \color{gray} 19.4
& \color{gray} 47.5 & \color{gray} 12.7 \\
\midrule
\multicolumn{12}{l}{\textit{Late-Guidance Decoding (Inference Optimization)}} \\
ZeroCap~\cite{tewel2022zerocap} & CVPR '22 & Text-Only
& 7.0 & 15.4 & 31.8 & 34.5 & 9.2 & -- & -- & -- & -- \\
MAGIC~\cite{su2022language} & arXiv '22 & Text-Only
& 12.9 & 17.4 & 39.9 & 49.3 & 11.3 & -- & -- & -- & -- \\
\midrule
\multicolumn{12}{l}{\textit{Prefix-Conditioned Methods (No External Memory)}} \\
CLOSE~\cite{gu2023can} & ICCV '23 & Text-Only
& 24.5 & 23.8 & -- & 81.2 & -- & -- & -- & -- & -- \\
CapDec~\cite{nukrai2022text} & EMNLP '22 & Text-Only
& 26.4 & 25.1 & 51.8 & 91.8 & -- & 17.3 & 18.6 & 35.7 & -- \\
ViECap~\cite{fei2023transferable} & ICCV '23 & Text-Only
& 27.2 & 24.8 & -- & 92.9 & 18.2 & 17.4 & 18.0 & 38.4 & 11.2 \\
C3$^*$~\cite{zhang2024connect} & ICLR '24
& Text + $\bar{\mu}_{\text{img}}$
& 27.7 & 25.0 & 52.0 & 93.3 & 18.3 & -- & -- & -- & -- \\
Diffusion Bridge$^*$~\cite{lee2025diffusionbridge} & CVPR '25
& Text + $\bar{\mu}_{\text{img}}$ (DDPM $M{=}600$)
& 28.7 & 25.1 & 52.4 & 96.4 & 18.7 & 17.4 & 18.6 & 38.5 & 11.2 \\
Diffusion Bridge$^*$ + Text Centroids & CVPR '25
& Text + $\bar{\mu}_{\text{img}}$ (DDPM $M{=}400$)
& 29.8 & 25.0 & 52.7 & 96.6 & 18.1 & -- & -- & -- & -- \\
\midrule
\multicolumn{12}{l}{\textit{Synthetic Image Generation}} \\
ReCap~\cite{liu2026entity} & ACM MM '26 & Synthetic Images
& 29.5 & \textbf{26.2} & -- & 99.4 & \textbf{19.4}
& 18.3 & 18.6 & 41.5 & 12.2 \\
\midrule
\multicolumn{12}{l}{\textit{Ours (AlignCap Framework)}} \\
AlignCap (Joint Training) & -- & Text-Only
& 30.9 & 26.0 & 53.4 & 101.7 & 18.9
& 18.0 & 18.0 & 36.6 & 11.6 \\
AlignCap (Sequential Training) & -- & Text-Only
& \textbf{31.6} & \textbf{26.2} & \textbf{53.9}
& \textbf{104.1} & 19.3
& \textbf{19.3} & \textbf{19.0} & \textbf{41.9} & \textbf{12.5} \\
\bottomrule
\end{tabular}%
}
\end{table*}

\subsection{Comparison with the State of the Art}
\label{subsec:sota_comparison}
The preceding analysis motivates AlignCap: a lightweight denoising projector trained entirely on text centroids to mitigate the vision--text modality gap. In this section we show how it relates to other recent methods in the zero-shot image captioning literature.

We report the results in Table~\ref{tab:sota_comparison}. 
All models are trained exclusively on MS-COCO text descriptions without paired image-caption data. 
In order to track the generalization abilities of the various approaches, other than reporting results by solely testing on the MS-COCO Karpathy test split, we also evaluate cross-domain transfer in a zero-shot manner on the Flickr30k test split ($1{,}000$ images). 

Among the methods, we report retrieval-augmented approaches (DeCap, MeaCap, IFCap) that operate in an advantaged setting by querying an external non-parametric sentence memory bank at inference time. Being not directly comparable to our approach due to the use of external corpus during inference, we report them greyed out in the table. ReCap instead relies on generating synthetic images via an offline text-to-image diffusion model. Note that C3~\cite{zhang2024connect} and Diffusion Bridge~\cite{lee2025diffusionbridge} also operate in an advantaged setting by subtracting the empirical test image centroid $\bar{\mu}_{\text{img}}$.

We report results on our AlignCap method in its two configurations. \emph{AlignCap (Sequential Training)} first trains the projector using the text-denoising objective, then freezes it while adapting the decoder through LoRA on projected text representations. Differently, \emph{AlignCap (Joint Training)}, optimizes the projector and decoder adapters together in a single training stage. Both variants use text-only supervision and the same inference architecture.

\paragraph{Overall in-domain results.}
    Operating strictly on text descriptions during training with no knowledge of target image distributions and no external memory bank, AlignCap achieves state-of-the-art results for memory-free zero-shot captioning. In a single-step joint training run, AlignCap reaches \textbf{101.7 CIDEr} ($30.9$ B@4, $26.0$ METEOR, $18.9$ SPICE), outperforming all prior memory-free methods as well as synthetic image generation (ReCap~\cite{liu2026entity} at $99.4$). With sequential adaptation, performance reaches \textbf{104.1 CIDEr} ($31.6$ B@4, $26.2$ METEOR, $19.3$ SPICE).
\paragraph{Overall cross-domain results.}
    Evaluating models trained on MS-COCO text descriptions directly on the Flickr30k test split assesses zero-shot domain robustness under visual and stylistic distribution shifts. Existing memory-free prefix-mapping models peak at $38.4$ CIDEr (ViECap), while Diffusion Bridge achieves $38.5$ CIDEr; synthetic-image generation (ReCap) reaches the highest result among the comparable competitors ($41.5$ CIDEr). Crucially, AlignCap with sequential training establishes a new memory-free cross-domain state of the art across all metrics with \textbf{41.9 CIDEr}, \textbf{19.3 B@4}, \textbf{19.0 METEOR}, and \textbf{12.5 SPICE}. Despite obtaining weaker results, AlignCap with Joint Training achieves $36.6$ CIDEr ($18.0$ B@4), surpassing DeCap ($35.7$) and CapDec ($35.7$). These results confirm that spherical multi-text centroiding and isotropic perturbation foster robust cross-modal generalization that transfers seamlessly to novel visual domains without requiring synthetic image rendering or complex diffusion.
\paragraph{Comparison with memory bank retrieval.}
    Despite using no external memory and being therefore not directly comparable with retrieval-augmented methods, AlignCap surpasses DeCap~\cite{li2023decap} by 12.9 CIDEr on MS-COCO and 6.2 CIDEr on Flickr30k. It also outperforms MeaCap$_{\text{InvLM}}$~\cite{zeng2024meacap} by 8.7 CIDEr on MS-COCO. Although IFCap~\cite{lee2024ifcap} retains higher scores on both datasets, AlignCap's best configuration narrows the gap to 3.9 CIDEr on MS-COCO and 5.6 CIDEr on Flickr30k. These comparisons are particularly notable because the retrieval-augmented methods (shaded in gray in Table~\ref{tab:sota_comparison}) rely on non-parametric memory banks containing hundreds of thousands of training sentences. AlignCap eliminates both their external storage requirements and test-time $k$NN retrieval overhead, using a purely parametric feed-forward adapter whose inference cost is independent of the train corpus size.

\paragraph{Comparison with Diffusion Bridge.}
    We compare directly against Diffusion Bridge~\cite{lee2025diffusionbridge}, the leading generative approach, which reports \textbf{96.4 CIDEr} in their paper on MS-COCO and \textbf{38.5 CIDEr} on Flickr30k (our reproduction using their public code yields $94.1$ CIDEr on MS-COCO). To evaluate the impact of our representations on their framework, we also retrain Diffusion Bridge using our averaged text representations ($T_{\text{centr}}$), which improves its performance to \textbf{96.6 CIDEr} and reduces its required sampling steps.
    Nonetheless, our feed-forward projector reaches \textbf{101.7 CIDEr} in a single-step run and \textbf{104.1 CIDEr} with sequential adaptation on MS-COCO, and \textbf{41.9 CIDEr} on Flickr30k, outperforming Diffusion Bridge across both benchmarks in a single forward pass without iterative diffusion sampling. We report more details and in-depth comparisons for Diffusion Bridge in Supplementary Material.

\paragraph{Comparison with test image mean subtraction methods.}
    Prior approaches such as C3~\cite{zhang2024connect} and Diffusion Bridge~\cite{lee2025diffusionbridge} gain substantial advantage by pre-computing and subtracting the empirical test image centroid $\bar{\mu}_{\text{img}}$ alongside the text centroid $\bar{\mu}_{\text{text}}$. When evaluated under this protocol, AlignCap scales to \textbf{105.5 CIDEr} ($32.2$ B@4), outperforming Diffusion Bridge by \textbf{+8.9 CIDEr} and C3 by \textbf{+12.2 CIDEr} (see Supplementary Material).

\paragraph{Outperforming synthetic-image generation without pixel compute.}
    Our framework outperforms ReCap~\cite{liu2026entity} ($99.4$ CIDEr on COCO, $41.5$ CIDEr on Flickr) by up to \textbf{4.7 CIDEr} points on MS-COCO and reaches \textbf{41.9 CIDEr} on Flickr30k, confirming that simple feature perturbation on averaged text representations is both computationally lighter (avoiding expensive offline image synthesis) and superior to generating artificial pixel images.

\begin{table}[t]
\centering
\small
\caption{Ablation on Number of Averaged Captions ($k$) with Frozen Decoder.}

\resizebox{\columnwidth}{!}{%
\setlength{\tabcolsep}{4pt}
\begin{tabular}{l c c c c c c}
\toprule
\textbf{Consensus Size ($k$)} & \textbf{B@4} & \textbf{M} & \textbf{R-L} & \textbf{CIDEr} & \textbf{S} & \textbf{R@5} \\
\midrule
$k = 1$ (Single Caption) & 19.3 & 24.0 & 47.3 & 75.6 & 18.3 & \textbf{93.5\%} \\
$k = 2$ (Pairwise Centroid) & 22.0 & 24.8 & 49.1 & 82.8 & 18.6 & 87.5\% \\
$k = 3$ (Triplet Centroid) & 22.8 & 25.1 & 49.9 & 86.6 & \textbf{18.9} & 86.5\% \\
$k = 4$ (Quadruplet Centroid) & 23.5 & \textbf{25.2} & \textbf{50.3} & 88.4 & \textbf{18.9} & 84.7\% \\
$k = 5$ (Full Consensus) & \textbf{23.7} & 25.1 & 50.2 & \textbf{88.7} & \textbf{18.9} & 82.2\% \\
\bottomrule
\end{tabular}%
}
\label{tab:ablation_cardinality}
\end{table}

\subsection{Ablation Study}

\subsubsection{Impact of Number of Averaged Captions ($k$)}
\label{subsec:cardinality_ablation}

To understand the importance of multi-caption averaging, we examine how performance scales with the number of captions used to compute centroids. 
A critical concern is isolating the benefit of centroiding from the confound of additional training data. 
We achieve this by holding the total training sample count strictly constant: we use only the first $k$ captions per image (rather than all $k$-combinations), yielding one centroid vector per training image and identical sample counts across all cardinalities.

Results are shown in Table~\ref{tab:ablation_cardinality}, computed with a frozen base text decoder. 
Scaling from single captions ($k=1$, $75.6$ CIDEr) to full consensus ($k=5$, $88.7$ CIDEr) yields a $+13.1$ point improvement, with consistent gains across metrics (B@4: $19.3 \to 23.7$). 
Since sample count is held constant, this improvement can be attributed principally to the averaged representation's ability to cancel out orthogonal syntactic and lexical variation on the unit hypersphere, rather than to data scaling.
We further validate that the centroiding mechanism does not require explicit image-caption correspondence: when caption groupings are simulated via $k$-NN retrieval of similar descriptions without ground-truth pairing, results are practically identical to ground-truth groupings (see Supplementary Material).

\subsubsection{Finding the optimal noise}
\label{subsec:tradeoff_analysis}

A critical question is understanding the optimal perturbation scale $\sigma$ for the denoising step. While noise bridges the vision-text domain gap, excessive noise corrupts fine-grained visual details. We therefore investigate the trade-off between captioning performance and preservation of instance-specific visual identity.

Since captioning metrics alone cannot capture semantic loss, we measure instance discriminability via Recall@$K$ ($R@K$) based on nearest-neighbor retrieval in text space: given a projected embedding $\hat{T}_i = \mathcal{P}_\theta(V_i) / \|\mathcal{P}_\theta(V_i)\|_2$, we compute cosine similarity against $N = 5,000$ validation images and measure the percentage of queries ranking their own image within the top-$K$. High $R@K$ indicates preserved visual identity, while low values reflect contraction toward generic prototypes.

\begin{figure}[t]
    \centering
    \includegraphics[width=\columnwidth]{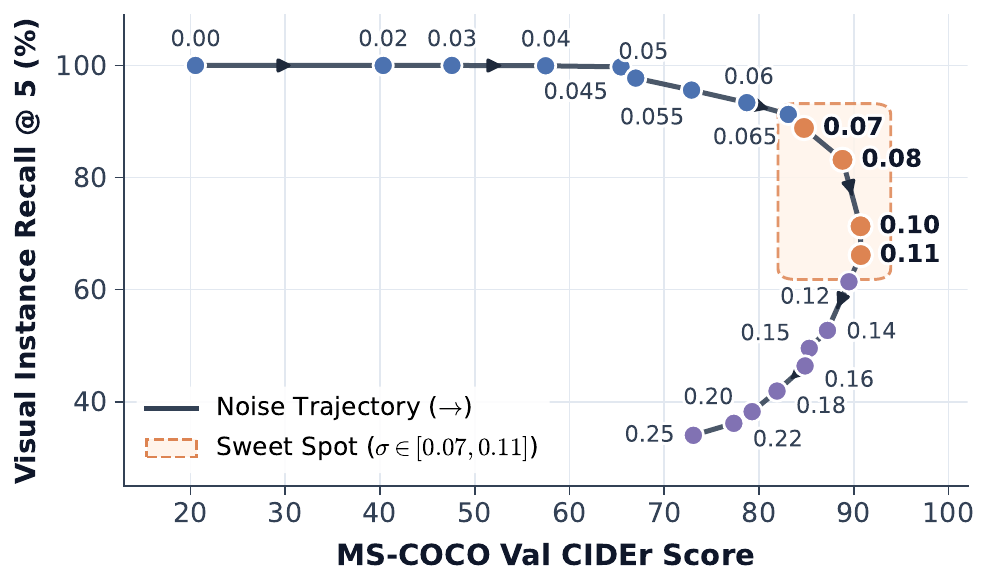}
    \caption{\textbf{Captioning quality vs. Visual Instance Discriminability Trade-Off.}
    Trajectory of downstream caption quality (Karpathy validation CIDEr,
    x-axis) versus visual instance discriminability
    (Visual Instance Recall@5, y-axis) across feature perturbation
    scales $\sigma \in [0.00, 0.25]$ under a frozen baseline
    text decoder.}
    \label{fig:noise_tradeoff_plot}
\end{figure}

Plotting the trade-off trajectory across $\sigma \in [0.00, 0.25]$ with a frozen text decoder (Figure~\ref{fig:noise_tradeoff_plot}): at $\sigma=0$, the projector learns identity mapping (perfect $R@5 \approx 100\%$, poor CIDEr $\approx 20.3$). As $\sigma$ increases to $[0.04, 0.11]$, CIDEr rises dramatically ($50.9 \to 88.8 \to 91.4$) as noise closes the geometric gap between distributions. The cost is reduced visual specificity: $R@5$ falls from $100\%$ to $83.2\%$ ($\sigma=0.08$) and $66.2\%$ ($\sigma=0.11$). This intentional trade-off reflects the need to abstract from fine-grained details toward categorical semantics. Beyond $\sigma=0.11$, both metrics decline sharply as excessive noise over-diffuses representations.

The operating range $\sigma \in [0.07, 0.11]$ offers a principled sweet spot: approximately $85$--$91$ CIDEr with substantial $R@5$ ($66$--$84\%$), balancing domain alignment and visual specificity. This empirically observed range aligns with theoretical predictions based on cross-modal angular separation (see Supplementary Material).

\section{Conclusion}
\label{sec:conclusion}

In this work we investigated the essential ingredients for zero-shot image captioning without paired image--text training. Our extensive study identifies two key components: averaging related caption embeddings to reduce phrasing variability, and denoising perturbed text representations to improve cross-modal alignment. Together, they enable effective captioning without iterative diffusion, external retrieval banks, or optimization-based visual inversion.

Our resulting lightweight framework, AlignCap, achieves 101.7 CIDEr with joint training and 104.1 CIDEr with sequential adaptation on MS-COCO, establishing a new memory-free state-of-the-art, employing a single feed-forward alignment step which only employs text training data. These findings highlight the value of carefully designed representations and training objectives over additional architectural complexity, and paves the way towards more targeted studies of data-efficient training approaches for vision-language models.

\section*{Acknowledgements}
We acknowledge the CINECA award under the ISCRA initiative, for the availability of high performance computing resources and support.
This work was partially supported by
FAIR -- Future Artificial Intelligence Research - Spoke 1 (PNRR M4C2 Inv. 1.3 PE00000013)
and
MUCES -- a MUltimedia platform for Content Enrichment and Search in audiovisual archives
(PRIN 2022 PNRR P2022BW7CW - CUP: B53D23026090001)
funded by the NextGenerationEU,
by the FoReLab and CrossLab projects (Departments of Excellence) funded by the Italian Ministry of Education and Research (MUR), and the NVIDIA Academic Grants Program 2026.

\section*{LLM Usage Statement}
We used LLM to polish the writing and for code writing. All research ideas, methods, experiments,
and results are by the authors, who reviewed all text and results and
take full responsibility for the content of this paper.

{
    \small
    \bibliographystyle{ieeenat_fullname}
    \bibliography{main}
}

\clearpage
\clearpage
\appendix

\section*{Supplementary Material}
\label{sec:supplementary}

This supplementary material complements the main paper with:
implementation details of the projector and of decoder adaptation (Section~\ref{sec:supp_impl});
the OVI-guided projector of Table~\ref{tab:factorial_ablation} (Section~\ref{sec:supp_ovi});
details on our Diffusion Bridge experiments (Section~\ref{sec:supp_diffusion_bridge});
results under the test-image mean subtraction protocol of C3 and Diffusion Bridge (Section~\ref{sec:supp_mean_subtraction});
alternatives for building averaged representations when captions are not grouped by image (Section~\ref{sec:supp_ungrouped});
a geometric reading of the noise scale and an ablation of the decoder adaptation noise (Section~\ref{sec:supp_noise});
an ablation of the projector architecture (Section~\ref{sec:supp_arch});
and qualitative examples (Section~\ref{sec:supp_qualitative}).
The code for training and inference is available at \url{https://github.com/Ruggero1912/AlignCap} and \url{https://paciosoft.com/AlignCap/}.

\paragraph{Notation and protocols.}
We follow the notation of the main paper.
$T_1$ denotes the CLIP embedding of a single caption and $\bar{t}$ (written $T_{\text{centr}}$ in tables) the normalized average of the embeddings of $k$ captions of the same image (Eq.~\ref{eq:centroid}), with $k=5$ unless stated otherwise.
The projector $\mathcal{P}_\theta$ is trained to recover $\bar{t}$ from its noisy version $\tilde{t}$ (Eq.~\ref{eq:noise_injection}) with noise scale $\sigma$; at inference it maps an image embedding $v=E_V(I)$ to $\hat{t}=\mathcal{P}_\theta(v)$.
$\sigma_{\text{dec}}$ denotes the noise scale used when adapting the decoder.
As in the main paper, we use three protocols:
\emph{frozen decoder}, where only the projector is trained and captions are generated with greedy decoding (as in Tables~\ref{tab:factorial_ablation} and~\ref{tab:ablation_cardinality});
\emph{Sequential Training} and \emph{Joint Training}, where the decoder is also adapted and captions are generated with beam search ($b=5$, length penalty $0.8$), as in Table~\ref{tab:sota_comparison}.
R@5 is the visual instance recall introduced in Section~\ref{subsec:tradeoff_analysis}.
All results are on the MS-COCO Karpathy test split (5{,}000 images) with CLIP ViT-B/32 unless noted otherwise.

\section{Implementation Details}
\label{sec:supp_impl}

\paragraph{Projector.}
The default projector $\mathcal{P}_\theta$ (Section~\ref{subsec:exp_setup}) applies LayerNorm to its $512$-dimensional input, followed by two residual blocks ($512 \to 2048 \to 512$, each with BatchNorm, ReLU, and dropout $p=0.1$); its output is multiplied by a learnable scalar (initialized to $0.2$) and added to the skip connection.
The output is $\ell_2$-normalized onto $\mathbb{S}^{511}$.
Alternative architectures are compared in Section~\ref{sec:supp_arch}.

\paragraph{Number of projector training samples.}
With $k=5$, each training image yields one averaged representation $\bar{t}$, \ie, $113{,}287$ training samples.
The two single-caption ($k=1$) baselines in the main paper differ in this respect.
The $T_1+\epsilon \to T_1$ row of Table~\ref{tab:factorial_ablation} ($71.6$ CIDEr) uses every training caption as a separate sample ($566{,}747$ samples).
The $k=1$ row of Table~\ref{tab:ablation_cardinality} ($75.6$ CIDEr) uses only the first caption of each image ($113{,}287$ samples), so that all values of $k$ are compared with the same number of samples.

\paragraph{Sequential Training.}
The projector is first trained with the frozen-decoder protocol (Section~\ref{subsec:exp_setup}) with $\sigma=0.08$
and then kept frozen.
We then adapt the decoder by fine-tuning the prefix projection $\mathbf{W}_{\text{prefix}}$ (Eq.~\ref{eq:prefix_projection}) and training LoRA~\cite{hu2021lora} adapters ($r=16$, $\alpha=32$) on the attention and MLP projections of the GPT-2 blocks (\texttt{c\_attn}, \texttt{c\_proj}, \texttt{c\_fc}), while all other decoder weights stay frozen.
The decoder is conditioned on projected text representations, perturbed with noise of scale $\sigma_{\text{dec}}=0.08$ applied on $\bar{t}$ before $\mathcal{P}_\theta$, 
and trained with the language modeling loss (Eq.~\ref{eq:causal_lm_loss}) with label smoothing $0.05$.
We train for $50$ epochs with AdamW (batch size $128$, learning rate $5\times10^{-5}$, weight decay $0.01$, cosine schedule with $5\%$ warm-up) and select the checkpoint with the lowest validation loss.

\paragraph{Caption pairing during decoder adaptation.}
Each averaged representation $\bar{t}_i$ is paired with each of the $5$ reference captions of its image, and the resulting pairs are shuffled across mini-batches as independent samples ($566{,}747$ pairs per epoch).
The decoder therefore sees several valid phrasings for the same conditioning vector, rather than a single target caption.

\paragraph{Joint Training.}
The projector is randomly initialized and trained together with $\mathbf{W}_{\text{prefix}}$ and the LoRA adapters for $50$ epochs, with the same optimizer, schedule, and caption pairing as above, and projector noise $\sigma=0.08$.
The objective is the sum of the projector loss (Eq.~\ref{eq:cosine_loss}) and the language modeling loss (Eq.~\ref{eq:causal_lm_loss}):
\begin{equation}
    \mathcal{L}_{\text{joint}} = \mathcal{L}_{\text{proj}} + \mathcal{L}_{\text{LM}} \,.
    \label{eq:joint_loss}
\end{equation}

\section{OVI-Guided vs.\ Text-Denoising Projector}
\label{sec:supp_ovi}

\begin{figure}[t]
    \centering
    \includegraphics[width=\columnwidth]{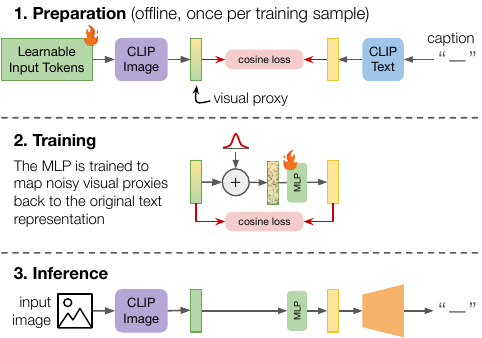}
    \caption{\textbf{Training the OVI-guided projector} (configuration \textcircled{\textbf{\scriptsize C}} of Table~\ref{tab:factorial_ablation}).
    \textbf{1.~Preparation:} a training caption is encoded by the CLIP text encoder into the target representation $t$ (with grouped captions, $t$ is their averaged representation $\bar{t}$); OVI~\cite{mistretta2025cross} then optimizes learnable input tokens of the frozen CLIP image encoder with a cosine loss until the output, the visual proxy $V_{\text{rec}}$ is aligned with $t$ (Eq.~\ref{eq:ovi}). This step is run offline, once per training sample.
    \textbf{2.~Training:} the projector $\mathcal{P}_\theta$ (MLP) is trained with the cosine loss of Eq.~\ref{eq:cosine_loss} to map the noisy proxy $V_{\text{rec}}+\epsilon$ back to $t$.
    \textbf{3.~Inference:} the image embedding is projected by $\mathcal{P}_\theta$ and fed to the caption decoder.
    The text-denoising projector \textcircled{\textbf{\scriptsize D}} skips step~1 and uses $t$ in place of the visual proxy in step~2.
    }
    \label{fig:supp_ovi_schema}
\end{figure}

Configurations \textcircled{\textbf{\scriptsize C}} and \textcircled{\textbf{\scriptsize D}} of Table~\ref{tab:factorial_ablation} train the same projector on different inputs: visual proxies obtained by Optimized Visual Inversion (OVI)~\cite{mistretta2025cross}, or noisy text representations.
Figure~\ref{fig:supp_ovi_schema} illustrates the OVI-guided pipeline.

\paragraph{OVI-guided projector.}
Given a training text representation $t$, OVI optimizes a set of learnable input tokens $z$ of the frozen CLIP visual encoder $E_V$ so that the resulting image embedding is aligned with $t$:
\begin{equation}
    V_{\text{rec}} = E_V(z^\ast) \,, \qquad z^\ast = \arg\min_{z} \; 1-\cos\big(E_V(z), t\big) \,,
    \label{eq:ovi}
\end{equation}
where the minimization is carried out by gradient descent through $E_V$.
The procedure does not depend on how $t$ is obtained: it can be a single caption embedding $T_1$ or an averaged representation $\bar{t}$, so OVI applies with or without grouping captions; in configuration \textcircled{\textbf{\scriptsize C}}, OVI uses $t=\bar{t}$, while Table~\ref{tab:factorial_ablation} varies the projector target between $T_1$ and $\bar{t}$.
This produces an image-like embedding for every training sample without using any image, at the cost of a separate optimization through $E_V$ per sample, run offline before projector training.
The projector is then trained to map the noisy proxy $V_{\text{rec}}+\epsilon$ (normalized as in Eq.~\ref{eq:noise_injection}) to $t$ with the loss of Eq.~\ref{eq:cosine_loss}.
The text-denoising projector is obtained by replacing $V_{\text{rec}}$ with $t$ itself, which removes the inversion step.

\paragraph{Comparison.}
With the same noise ($\sigma=0.08$) and the same averaged targets, the two projectors reach $89.1$ and $88.8$ CIDEr with the frozen decoder (Table~\ref{tab:factorial_ablation}).
Inverting the visual encoder therefore brings no measurable benefit once the projector is trained with noise, while adding an offline optimization for every training sample.

\section{Diffusion Bridge Details}
\label{sec:supp_diffusion_bridge}

We use the public code of Diffusion Bridge~\cite{lee2025diffusionbridge} and refer to the original paper for its formulation.
At inference, the image embedding, centered with the mean test-image embedding $\bar{\mu}_{\text{img}}$, is injected at an intermediate timestep $M$ of the diffusion process and denoised with $S$ DDIM steps; the resulting text-like embedding conditions the decoder.

\paragraph{Settings used in the main paper.}
\emph{Table~\ref{tab:factorial_ablation}, configuration \textcircled{\textbf{\scriptsize B}}:} the Diffusion Bridge model trained on single captions transports image embeddings ($M=600$), which are then fed to the same frozen decoder used for all other configurations of that table.
\emph{Table~\ref{tab:sota_comparison}:} we report the published numbers of Diffusion Bridge ($96.4$ CIDEr); our reproduction with the public code reaches $94.1$ CIDEr (Table~\ref{tab:supp_mean_subtraction}).
We also retrain it with the averaged representations $\bar{t}$ as diffusion targets, all other settings unchanged (``Diffusion Bridge + Text Centroids'' in Table~\ref{tab:sota_comparison}).

\paragraph{Injection timestep $M$.}
Table~\ref{tab:supp_db_step_sweep} varies $M$ for the model trained on averaged representations.
Small values of $M$ leave the image embedding too far from the text distribution ($75.1$ CIDEr at $M=100$).
CIDEr peaks at $M=400$ ($96.6$), which is the setting reported in Table~\ref{tab:sota_comparison}, and decreases slightly at $M=600$, the value used by the original model ($94.1$).
A plausible explanation is that averaged targets are more compact than single captions, so a shorter reverse trajectory suffices.
Note that $M$ sets the starting point of the reverse process, whereas the number of denoiser evaluations is set by $S$: with $S=5$, Diffusion Bridge still requires five sequential network evaluations per image, against a single projector pass for AlignCap.

\begin{table}[t]
\centering
\small
\caption{\textbf{Injection timestep $M$ for Diffusion Bridge trained on averaged representations} ($x_0$-prediction, $S=5$ DDIM steps, beam search $b=5$). The $M=400$ row is reported in Table~\ref{tab:sota_comparison}.}
\label{tab:supp_db_step_sweep}
\setlength{\tabcolsep}{5pt}
\begin{tabular}{c ccccc}
\toprule
$M$ & \textbf{B@4} & \textbf{METEOR} & \textbf{ROUGE-L} & \textbf{CIDEr} & \textbf{SPICE} \\
\midrule
100 & 22.1 & 21.4 & 46.6 & 75.1 & 14.8 \\
200 & 28.3 & 24.2 & 51.4 & 91.9 & 17.5 \\
250 & 29.1 & 24.6 & 52.0 & 93.8 & 17.7 \\
300 & 29.5 & 24.9 & 52.4 & 95.7 & 18.0 \\
350 & 29.6 & 24.9 & 52.5 & 95.9 & \textbf{18.1} \\
\rowcolor{gray!8}
400 & \textbf{29.8} & \textbf{25.0} & \textbf{52.7} & \textbf{96.6} & \textbf{18.1} \\
600 & 29.0 & 24.6 & 52.3 & 94.1 & 17.7 \\
\bottomrule
\end{tabular}
\end{table}

\paragraph{Number of DDIM steps $S$ and prediction target.}
Table~\ref{tab:supp_db_discretization} varies $S$ at $M=600$ for two parameterizations of the single-caption denoiser (with prefix re-normalization enabled, accounting for the minor $93.9$ vs.\ $94.1$ difference at $S=5$).
In noise ($\epsilon$) prediction, the denoiser predicts the added Gaussian noise at each reverse step, whereas in $x_0$ prediction it directly predicts the clean target text embedding.
With noise ($\epsilon$) prediction, five steps are not sufficient ($63.5$ CIDEr) and twenty steps are needed to approach $87$ CIDEr.
With $x_0$ prediction, results are stable between $5$ and $20$ steps ($93.5$--$94.0$ CIDEr).
We therefore use $x_0$ prediction with $S=5$ for all Diffusion Bridge results, which is also its most favorable setting in terms of inference cost.

\begin{table}[t]
\centering
\small
\caption{\textbf{DDIM steps $S$ and denoiser parameterization for Diffusion Bridge} (single-caption model, $M=600$, beam search $b=5$).}
\label{tab:supp_db_discretization}
\setlength{\tabcolsep}{5pt}
\begin{tabular}{l c cccc}
\toprule
\textbf{Prediction} & $S$ & \textbf{B@4} & \textbf{METEOR} & \textbf{ROUGE-L} & \textbf{CIDEr} \\
\midrule
noise ($\epsilon$) & 5  & 21.3 & 20.0 & 45.9 & 63.5 \\
noise ($\epsilon$) & 10 & 26.6 & 23.4 & 50.5 & 86.2 \\
noise ($\epsilon$) & 20 & 27.0 & 23.6 & 50.7 & 87.3 \\
\midrule
$x_0$ & 5  & \textbf{29.1} & \textbf{24.6} & \textbf{52.4} & 93.9 \\
$x_0$ & 10 & 28.8 & 24.5 & 52.1 & 93.5 \\
$x_0$ & 20 & 28.9 & 24.5 & 52.2 & \textbf{94.0} \\
\bottomrule
\end{tabular}
\end{table}

\section{Results with Test-Image Mean Subtraction}
\label{sec:supp_mean_subtraction}

C3~\cite{zhang2024connect} and Diffusion Bridge~\cite{lee2025diffusionbridge} reduce the modality gap by subtracting a mean embedding from each modality before normalization: the mean training text embedding $\bar{\mu}_{\text{text}}$ from text representations, and the mean \emph{test}-image embedding $\bar{\mu}_{\text{img}}$ from image representations.
Because $\bar{\mu}_{\text{img}}$ is computed on the test images, these methods use statistics of the target image distribution, which AlignCap does not use in any of the main results (methods marked with $^*$ in Table~\ref{tab:sota_comparison}).
For a like-for-like comparison, we also evaluate AlignCap under this protocol.

\paragraph{Protocol.}
We replace the averaged representations and image embeddings with their centered and renormalized versions,
\begin{equation}
    \bar{t}_{\text{c}} = \frac{\bar{t}-\bar{\mu}_{\text{text}}}{\|\bar{t}-\bar{\mu}_{\text{text}}\|_2} \,,
    \qquad
    v_{\text{c}} = \frac{v-\bar{\mu}_{\text{img}}}{\|v-\bar{\mu}_{\text{img}}\|_2} \,,
    \label{eq:mean_subtraction}
\end{equation}
where $\bar{\mu}_{\text{text}}$ is the mean of the training averaged representations 
and $\bar{\mu}_{\text{img}}$ the mean over the $5{,}000$ test images.
The projector is trained to denoise $\bar{t}_{\text{c}}$ and is applied to $v_{\text{c}}$ at inference; everything else follows Sequential Training.
The best projector noise increases to $\sigma=0.13$, compared with $0.07$--$0.08$ without centering, while we keep $\sigma_{\text{dec}}=0.08$.
Centering removes the mean direction of each modality, which changes the distances between corresponding image and text embeddings and hence the noise scale needed to cover them (see Section~\ref{sec:supp_noise}).

\paragraph{Results.}
Under this protocol, AlignCap reaches $105.5$ CIDEr (Table~\ref{tab:supp_mean_subtraction}), $+1.4$ over its Sequential Training result without centering ($104.1$), $+8.9$ over Diffusion Bridge trained on our averaged representations, and $+12.2$ over C3.

\begin{table}[t]
\centering
\small
\caption{\textbf{Comparison under test-image mean subtraction} (all methods subtract $\bar{\mu}_{\text{img}}$ computed on the test images; beam search $b=5$).}
\label{tab:supp_mean_subtraction}
\resizebox{\columnwidth}{!}{%
\setlength{\tabcolsep}{4pt}
\begin{tabular}{l ccccc}
\toprule
\textbf{Method} & \textbf{B@4} & \textbf{METEOR} & \textbf{ROUGE-L} & \textbf{CIDEr} & \textbf{SPICE} \\
\midrule
C3~\cite{zhang2024connect} & 27.7 & 25.0 & 52.0 & 93.3 & 18.3 \\
Diffusion Bridge~\cite{lee2025diffusionbridge} (published) & 28.7 & 25.1 & 52.4 & 96.4 & 18.7 \\
Diffusion Bridge (our reproduction, $M{=}600$) & 29.1 & 24.6 & 52.4 & 94.1 & 17.9 \\
Diffusion Bridge + Text Centroids ($M{=}400$) & 29.8 & 25.0 & 52.7 & 96.6 & 18.1 \\
\midrule
AlignCap, Sequential ($\sigma{=}0.13$, $\sigma_{\text{dec}}{=}0.08$) & \textbf{32.2} & \textbf{26.4} & \textbf{54.2} & \textbf{105.5} & \textbf{19.4} \\
\bottomrule
\end{tabular}%
}
\end{table}

\section{Averaging Without Caption Groups}
\label{sec:supp_ungrouped}

In the main paper, each averaged representation $\bar{t}$ (Eq.~\ref{eq:centroid}) is built from the $5$ captions that MS-COCO provides for the same image.
Many text corpora do not provide such groups.
Here we study two ways to build groups of $k=5$ captions starting from a single caption, the \emph{anchor}:
(i) generating $4$ additional captions with a large language model (LLM), as suggested in Section~\ref{subsec:consensus_centroid}; and
(ii) retrieving the $4$ captions closest to the anchor in CLIP text space ($k$NN).
We first compare all options in a controlled setting with $10{,}000$ anchors (Section~\ref{sec:supp_ungrouped_10k}), which keeps LLM generation affordable, and then evaluate $k$NN grouping on the full training set (Section~\ref{sec:supp_knn_full}).

\subsection{Controlled Comparison on 10k Anchors}
\label{sec:supp_ungrouped_10k}

\paragraph{Protocol.}
We sample $10{,}000$ training images with a fixed seed and use the first caption of each image as anchor for all strategies.
\begin{itemize}
    \item \textbf{LLM generation.} We prompt Qwen3.5-9B (\texttt{bfloat16}, non-thinking mode, top-$p=0.9$, top-$k=50$, repetition penalty $1.05$, at most $160$ new tokens) to write $4$ additional captions for each anchor in a single pass. We test two prompts.
    \emph{Paraphrase} (temperature $0.7$): with the system prompt ``\textit{You are a helpful assistant that writes natural, concise MS-COCO style image captions.}'', the model is asked for $4$ alternative captions that preserve all objects, attributes, counts, actions, and spatial relations without adding details.
    \emph{Few-shot} (temperature $0.8$): the model is shown $4$ real MS-COCO $5$-caption groups (from images outside the $10$k subset) and asked to imagine the scene behind the anchor and write $4$ captions that vary perspective, focus, and phrasing.
    \item \textbf{$k$NN retrieval.} Each anchor retrieves its $4$ nearest neighbors by cosine similarity in CLIP ViT-B/32 text space from all $566{,}747$ training captions, excluding the $5$ captions of the anchor's own image, so that the original MS-COCO group can never be recovered. \emph{With replacement}, each anchor retrieves its neighbors independently; \emph{without replacement}, a caption can belong to at most one group (anchors and captions already assigned are excluded).
\end{itemize}
All groups contain $5$ captions, so all strategies train on the same number of samples ($10{,}000$ averaged representations).
Note that the $k$NN retrieval pool is the full training corpus, whereas the MS-COCO groups and LLM groups only use captions of the $10$k subset (or generated from it).
All projectors are trained with the frozen-decoder protocol ($\sigma=0.08$, $150$ epochs) and evaluated on the full test split.

\begin{table}[t]
\centering
\small
\caption{\textbf{Building groups of $k=5$ captions from $10{,}000$ anchors} (frozen decoder, $\sigma=0.08$, greedy decoding).}
\label{tab:supp_llm_vs_knn_10k}
\resizebox{\columnwidth}{!}{%
\setlength{\tabcolsep}{4pt}
\begin{tabular}{l ccccc}
\toprule
\textbf{Grouping} & \textbf{B@4} & \textbf{METEOR} & \textbf{ROUGE-L} & \textbf{CIDEr} & \textbf{R@5} \\
\midrule
$k=1$ (anchor only) & 18.3 & 23.9 & 46.5 & 70.2 & \textbf{89.9} \\
\midrule
LLM, paraphrase & 15.1 & 23.5 & 44.3 & 60.2 & 88.1 \\
LLM, few-shot & 14.6 & 23.7 & 43.9 & 54.8 & 87.5 \\
\midrule
MS-COCO groups & 22.1 & 24.3 & 49.1 & 82.8 & 76.4 \\
$k$NN, with replacement & 22.5 & \textbf{24.4} & \textbf{49.4} & 82.8 & 80.0 \\
$k$NN, without replacement & \textbf{22.7} & \textbf{24.4} & \textbf{49.4} & \textbf{83.4} & 79.5 \\
\bottomrule
\end{tabular}%
}
\end{table}

\paragraph{Results.}
Table~\ref{tab:supp_llm_vs_knn_10k} shows a clear difference between generated and retrieved captions.
\begin{itemize}
    \item \textbf{LLM groups perform worse than the anchor alone} ($60.2$ and $54.8$ vs.\ $70.2$ CIDEr).
    Paraphrases stay very close to the anchor (mean pairwise cosine similarity within a group $0.922$; cosine similarity between the averaged representation and the anchor $0.974$), so averaging adds little information while the projector is trained on synthetic phrasing.
    Few-shot prompting yields more diverse groups (mean pairwise cosine similarity $0.822$), but the generated captions may add details that are not in the scene described by the anchor.
    We consider these explanations likely, but we have not tested them in isolation.
    \item \textbf{$k$NN groups match MS-COCO groups} ($82.8$--$83.4$ vs.\ $82.8$ CIDEr, $+12.6$ to $+13.2$ over $k=1$), with $3.1$--$3.6$ points higher R@5.
    Retrieved captions are written by humans and describe similar scenes, which appears to provide the useful variation that averaging relies on.
\end{itemize}
Given these results, we evaluate only $k$NN grouping on the full training set.

\subsection{$k$NN Grouping on the Full Training Set}
\label{sec:supp_knn_full}

\paragraph{Protocol.}
We repeat the $k$NN grouping of Section~\ref{sec:supp_ungrouped_10k} with all $113{,}287$ training images as anchors (first caption of each image), again excluding the anchor's own image from retrieval.
Without replacement, $113{,}287 \times 4 = 453{,}148$ distinct neighbors must be drawn from the $566{,}747$ training captions.
We evaluate the resulting projectors with the frozen decoder ($\sigma=0.08$, greedy decoding), and with decoder adaptation (Sequential and Joint Training, beam search).
For decoder adaptation, each averaged representation is paired with the $5$ captions of its $k$NN group (the anchor and its $4$ neighbors) instead of the MS-COCO captions of the image ($566{,}435$ pairs per epoch).

\begin{table}[t]
\centering
\small
\caption{\textbf{$k$NN grouping on the full training set} ($113{,}287$ anchors, $k=5$). Top: frozen decoder ($\sigma=0.08$, greedy decoding); the first two rows are from Table~\ref{tab:ablation_cardinality}. Bottom: decoder adaptation (beam search $b=5$); the MS-COCO rows are from Table~\ref{tab:sota_comparison}. Bold: best within each block. R@5 is computed on the projector output.}
\label{tab:supp_knn_full}
\resizebox{\columnwidth}{!}{%
\setlength{\tabcolsep}{4pt}
\begin{tabular}{l ccccc}
\toprule
\textbf{Grouping} & \textbf{B@4} & \textbf{METEOR} & \textbf{ROUGE-L} & \textbf{CIDEr} & \textbf{R@5} \\
\midrule
\multicolumn{6}{l}{\textit{Frozen decoder}} \\
$k=1$ (anchor only) & 19.3 & 24.0 & 47.3 & 75.6 & \textbf{93.5} \\
MS-COCO groups & 23.7 & \textbf{25.1} & 50.2 & 88.7 & 82.2 \\
$k$NN, without replacement & 21.3 & 24.6 & 48.6 & 81.4 & 83.0 \\
$k$NN, with replacement & \textbf{24.6} & 24.9 & \textbf{50.4} & \textbf{90.3} & 81.7 \\
\midrule
\multicolumn{6}{l}{\textit{Joint Training}} \\
MS-COCO groups & \textbf{30.9} & \textbf{26.0} & \textbf{53.4} & \textbf{101.7} & 85.0 \\
$k$NN, without replacement & 27.8 & 25.0 & 51.9 & 94.6 & 89.6 \\
$k$NN, with replacement & 29.3 & 25.4 & 52.3 & 97.2 & \textbf{91.4} \\
\midrule
\multicolumn{6}{l}{\textit{Sequential Training}} \\
MS-COCO groups & \textbf{31.6} & \textbf{26.2} & \textbf{53.9} & \textbf{104.1} & 82.2 \\
$k$NN, without replacement & 31.2 & 25.7 & 53.4 & 100.5 & 83.0 \\
$k$NN, with replacement & 31.0 & 26.0 & 53.4 & 101.7 & 81.7 \\
\bottomrule
\end{tabular}%
}
\end{table}

\paragraph{Results.}
With the frozen decoder (Table~\ref{tab:supp_knn_full}, top), $k$NN groups with replacement slightly outperform MS-COCO groups ($90.3$ vs.\ $88.7$ CIDEr) with similar R@5 ($81.7$ vs.\ $82.2$), consistent with the observation in Section~\ref{subsec:cardinality_ablation}.
Without replacement, the gain over $k=1$ is smaller ($81.4$ CIDEr, $+5.8$): at this scale, assigning each caption to a single group exhausts the closest neighbors, so later anchors receive less similar captions.
This differs from the $10$k setting, where the pool is large relative to the number of anchors and both variants perform alike.

With decoder adaptation (Table~\ref{tab:supp_knn_full}, bottom), $k$NN groups remain competitive but no longer match MS-COCO groups.
With Sequential Training, they reach $101.7$ CIDEr, $2.4$ below MS-COCO groups; with Joint Training, they reach $97.2$ CIDEr, $4.5$ below.
In this setting the neighbors also serve as target captions for the decoder, and captions of other images are, by construction, less accurate descriptions of the anchor's scene than captions of the same image.
Even so, Sequential Training with $k$NN groups outperforms all prior memory-free methods in Table~\ref{tab:sota_comparison} without using any image-level caption grouping.

\paragraph{Why we use MS-COCO groups in the main paper.}
MS-COCO groups are part of the standard benchmark, require no retrieval choices (retrieval pool, similarity, replacement policy), and are the same information used by prior text-only methods~\cite{nukrai2022text,gu2023can}.
The results above indicate that AlignCap does not depend on them.

\section{Geometry of the Modality Gap and Noise Scales}
\label{sec:supp_noise}

This section complements the noise analysis of Section~\ref{subsec:tradeoff_analysis}.
We visualize the effect of the projector on image embeddings, relate the projector noise $\sigma$ to the measured separation between image and text embeddings, and ablate the noise $\sigma_{\text{dec}}$ used during decoder adaptation.
Images are used here only for analysis, never for training or for selecting hyperparameters.

\begin{figure}[t]
    \centering
    \includegraphics[width=0.95\columnwidth]{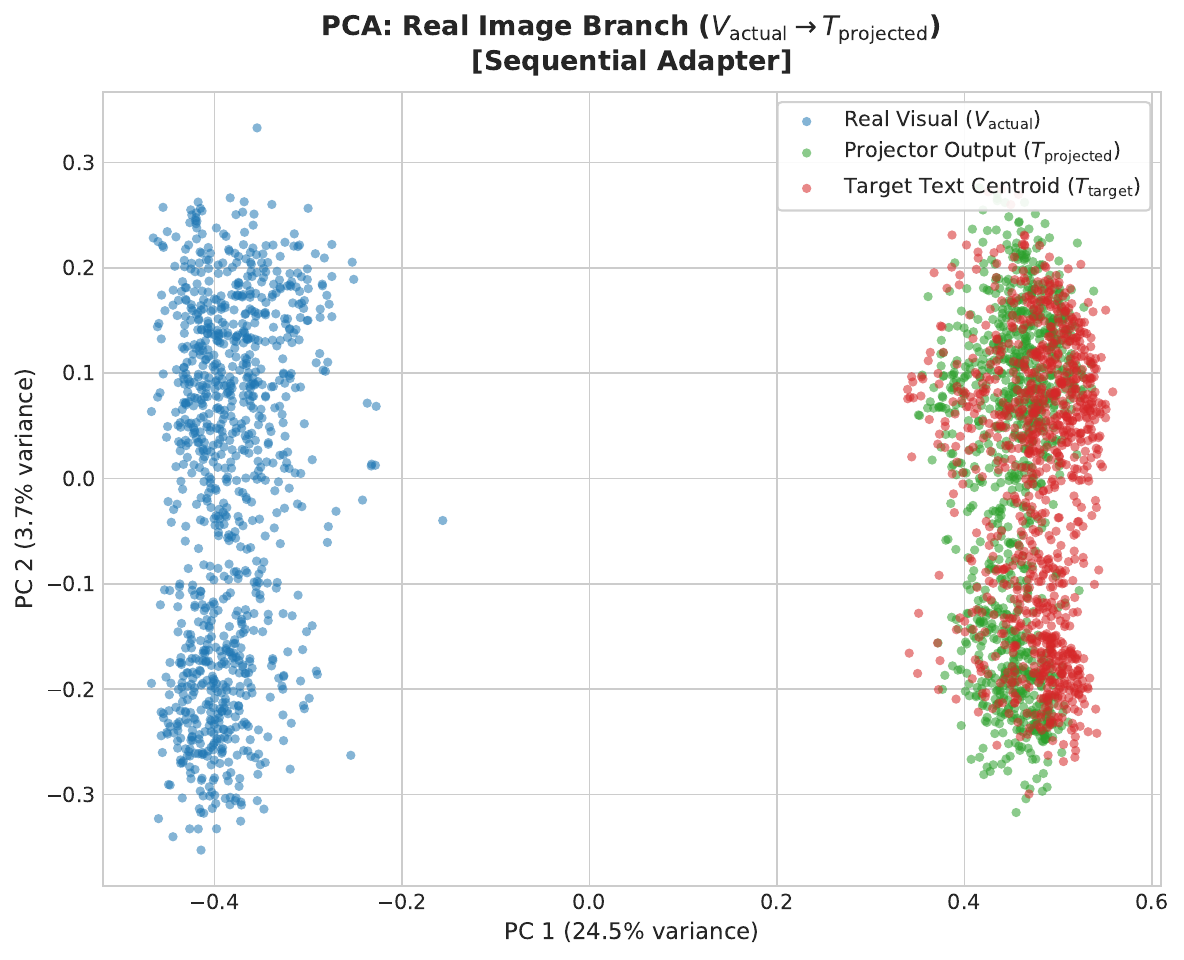}
    \caption{\textbf{PCA of CLIP ViT-B/32 embeddings} for $1{,}000$ MS-COCO test images.
    Blue: image embeddings $v$ (legend: $V_{\text{actual}}$).
    Red: averaged representations $\bar{t}$ of the corresponding captions ($T_{\text{target}}$).
    Green: projector outputs $\hat{t}=\mathcal{P}_\theta(v)$ ($T_{\text{projected}}$), using the projector of AlignCap (Sequential Training).}
    \label{fig:supp_pca_modality_gap}
\end{figure}

\paragraph{Visualization.}
Figure~\ref{fig:supp_pca_modality_gap} shows a 2D PCA projection of $1{,}000$ test images: their image embeddings $v$, the averaged representations $\bar{t}$ of their captions, and the projector outputs $\hat{t}=\mathcal{P}_\theta(v)$ (Sequential Training projector).
Image and text embeddings are separated along the first principal component, which captures $24.5\%$ of the variance.
The projector moves image embeddings onto the region occupied by the averaged text representations, although without using any image during training.

\subsection{A Geometric Reference for the Projector Noise}
\label{sec:supp_sigma_star}

\begin{figure}[t]
    \centering
    \resizebox{0.85\columnwidth}{!}{\begin{tikzpicture}[scale=2.2, >=Stealth]
    \shade[ball color=gray!8, opacity=0.4] (0,0) circle (1);
    \draw[thick, color=gray!60] (0,0) circle (1);
    
    \draw[dashed, color=gray!40] (1,0) arc (0:180:1 and 0.28);
    \draw[thick, color=gray!50] (-1,0) arc (180:360:1 and 0.28);
    \draw[dashed, color=gray!30] (0,1) arc (90:270:0.28 and 1);
    \draw[thick, color=gray!40] (0,-1) arc (-90:90:0.28 and 1);

    \coordinate (T) at (0.35, 0.45);
    \coordinate (V) at (-0.42, 0.25);
    \coordinate (O) at (0, 0);

    \draw[thick, color=orange!80, dashed, fill=orange!15, fill opacity=0.4] (T) circle (0.35);
    \node[scale=0.7, color=orange!90!black, above right] at (0.42, 0.65) {$\sigma=0.03$ ($d_{\text{sphere}} \approx 0.59$)};

    \draw[thick, color=teal!80, fill=teal!10, fill opacity=0.25] (T) circle (0.70);
    \node[scale=0.7, color=teal!90!black, below right] at (0.48, -0.18) {$\sigma=0.08$ ($d_{\text{sphere}} \approx 1.02$)};

    \draw[thick, color=purple!80, dashed] (T) -- (V) node[midway, above, scale=0.75, color=purple!90!black] {$d_{\text{chordal}} \approx 1.15$};

    \fill[red!70!black] (T) circle (0.04);
    \node[above, scale=0.8, color=red!70!black] at (0.35, 0.49) {$\bar{t}$ \scriptsize(text)};

    \fill[blue!70!black] (V) circle (0.04);
    \node[left, scale=0.8, color=blue!70!black] at (-0.44, 0.25) {$v$ \scriptsize(image)};

    \fill[black!50] (O) circle (0.02);
    \node[below left, scale=0.6, color=black!60] at (O) {$\mathbf{0}$};
\end{tikzpicture}}
    \caption{\textbf{Noise scale vs.\ modality gap on $\mathbb{S}^{D-1}$} (schematic, not to scale).
    With small noise ($\sigma=0.03$, $d_{\mathrm{sphere}}\approx0.59$), noisy inputs remain close to the averaged representation $\bar{t}$, far from the image embedding $v$ ($d_{\mathrm{chordal}}\approx1.15$).
    At $\sigma=0.08$--$0.11$ ($d_{\mathrm{sphere}}\approx1.02$--$1.12$), the typical displacement approaches the measured gap.}
    \label{fig:sphere_gap}
\end{figure}
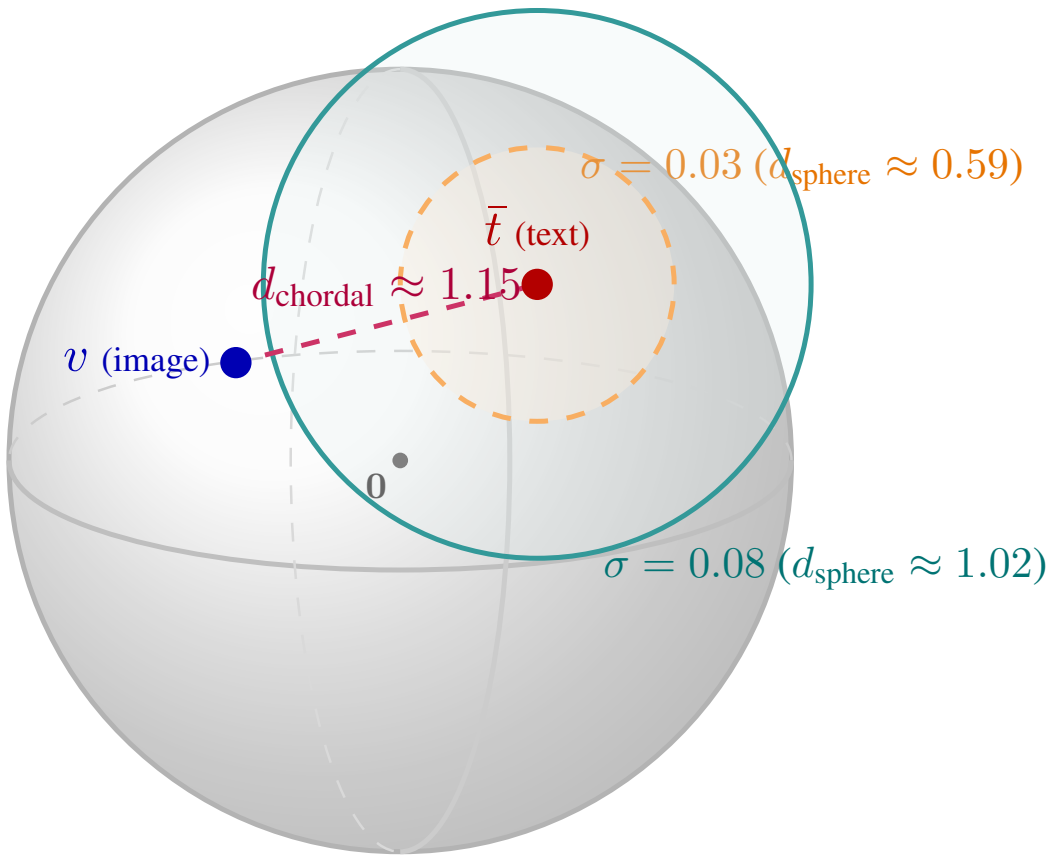

We relate $\sigma$ to the modality gap by asking at which noise scale a noisy input $\tilde{t}$ lies, on average, as far from its clean target $\bar{t}$ as an image embedding lies from the averaged representation of its captions (Figure~\ref{fig:sphere_gap}).

\paragraph{Measured separation.}
For unit vectors $v$ and $\bar{t}$, the chordal distance is determined by their cosine similarity:
\begin{equation}
d_{\mathrm{chordal}} = \|v-\bar{t}\|_2 = \sqrt{2-2\langle v,\bar{t}\rangle} \,.
\label{eq:chordal_dist}
\end{equation}
On the $5{,}000$ validation images, image embeddings and the averaged representations of their captions have mean cosine similarity $c_{\mathrm{VT}} = 0.335 \pm 0.027$, \ie, mean chordal distance $1.153 \pm 0.024$.

\paragraph{Displacement induced by the noise.}
For the noisy input of Eq.~\ref{eq:noise_injection}, the cosine similarity with the clean target is
\begin{equation}
\langle\tilde{t},\bar{t}\rangle
= \frac{1+\langle\epsilon,\bar{t}\rangle}{\sqrt{1+2\langle\epsilon,\bar{t}\rangle+\|\epsilon\|_2^2}} \,.
\end{equation}
In high dimension, $\|\epsilon\|_2^2$ concentrates around $D\sigma^2$, while $\langle\epsilon,\bar{t}\rangle$ has zero mean and standard deviation $\sigma$.
Neglecting these fluctuations gives the typical cosine similarity and chordal distance between the noisy input and its target:
\begin{equation}
c(\sigma)\approx\frac{1}{\sqrt{1+D\sigma^2}} \,,
\qquad
d_{\mathrm{sphere}}(\sigma)\approx\sqrt{2-\frac{2}{\sqrt{1+D\sigma^2}}} \,.
\label{eq:coverage_radius}
\end{equation}
Because of the normalization, this distance is bounded and grows much more slowly than the norm of the noise, $\sigma\sqrt{D}$.

\paragraph{Reference scale.}
Setting $c(\sigma^\ast)=c_{\mathrm{VT}}$ gives
\begin{equation}
\sigma^\ast = \sqrt{\frac{c_{\mathrm{VT}}^{-2}-1}{D}} = \sqrt{\frac{0.335^{-2}-1}{512}} \approx 0.124 \,.
\label{eq:critical_threshold}
\end{equation}
This reference agrees with the behavior observed in Section~\ref{subsec:tradeoff_analysis} and Figure~\ref{fig:noise_tradeoff_plot}.
For small noise (\eg, $\sigma=0.03$, $d_{\mathrm{sphere}}\approx0.59$), noisy inputs stay much closer to their targets than image embeddings are, and captioning quality remains low.
CIDEr rises steeply as $d_{\mathrm{sphere}}$ approaches the measured gap, reaching $88.8$ at $\sigma=0.08$ ($d_{\mathrm{sphere}}\approx1.02$) and $91.4$ at $\sigma=0.11$ ($d_{\mathrm{sphere}}\approx1.12$), just below $\sigma^\ast$.
For larger noise, both CIDEr and R@5 decrease, as the noise moves training inputs farther from their targets than image embeddings typically are.
This estimate only matches distances: isotropic noise displaces $\bar{t}$ in random directions, whereas the modality gap has a dominant common direction (Figure~\ref{fig:supp_pca_modality_gap}).
We therefore use $\sigma^\ast$ as an order of magnitude for the useful noise range, not as the optimal value.

\subsection{Decoder Adaptation Noise}
\label{sec:supp_sigma_dec}

When the decoder is adapted (Sequential Training), its input representations are perturbed with noise of scale $\sigma_{\text{dec}}$ (Section~\ref{sec:supp_impl}).
Table~\ref{tab:supp_sigma_dec} varies $\sigma_{\text{dec}}$ with the projector fixed to the one trained with $\sigma = 0.08$.
Without decoder noise ($\sigma_{\text{dec}}=0.00$), test CIDEr drops sharply to $90.9$ ($-13.2$ below $\sigma_{\text{dec}}=0.08$): the decoder overfits to exact projected text coordinates and generalizes poorly to real image embeddings.
All values between $0.08$ and $0.12$ give test CIDEr between $102.7$ and $104.5$, while $\sigma_{\text{dec}}=0.06$ is clearly lower ($100.3$).
Validation and test CIDEr do not peak at the same value ($0.12$ and $0.10$, respectively); we use $\sigma_{\text{dec}}=0.08$ for all results in the main paper, equal to the default projector noise, and did not tune it further.

The two noise scales play different roles.
The projector noise $\sigma$ determines how far from the text distribution the projector learns to map inputs back, and must be comparable to the modality gap (Section~\ref{sec:supp_sigma_star}).
The decoder noise $\sigma_{\text{dec}}$ makes the decoder tolerant to the residual error of the projector: at test time, $\hat{t}=\mathcal{P}_\theta(v)$ is close to, but not exactly on, the text representations seen during training (Figure~\ref{fig:supp_pca_modality_gap}).

\begin{table}[t]
\centering
\small
\caption{\textbf{Decoder adaptation noise $\sigma_{\text{dec}}$} (Sequential Training, $k=5$, beam search $b=5$, checkpoint with lowest validation loss). The row $\sigma_{\text{dec}}=0.08$ is AlignCap (Sequential Training) in Table~\ref{tab:sota_comparison}.}
\label{tab:supp_sigma_dec}
\setlength{\tabcolsep}{8pt}
\begin{tabular}{c ccc}
\toprule
$\sigma_{\text{dec}}$ & \textbf{CIDEr (val)} & \textbf{CIDEr (test)} & \textbf{B@4 (test)} \\
\midrule
0.00 & 98.3 & 90.9 & 26.2 \\
0.06 & 103.8 & 100.3 & 29.8 \\
\rowcolor{gray!8}
0.08 & 104.8 & 104.1 & 31.6 \\
0.10 & 107.6 & \textbf{104.5} & \textbf{32.3} \\
0.12 & \textbf{108.2} & 102.7 & 31.8 \\
\bottomrule
\end{tabular}
\end{table}

\section{Projector Architecture}
\label{sec:supp_arch}

Table~\ref{tab:supp_arch} compares projector architectures under decoder adaptation: a linear layer (optionally followed by LayerNorm), a 2-layer MLP without residual connections, and residual MLPs with one or two blocks (our default, Section~\ref{sec:supp_impl}).
We also include a baseline without projector, where the decoder is adapted directly on noisy averaged representations and receives image embeddings $v$ at test time, similarly to CapDec~\cite{nukrai2022text}.
All projectors are trained with the frozen-decoder protocol at $\sigma=0.06$, which explains why the default projector reaches $100.1$ CIDEr here instead of the $104.1$ of Table~\ref{tab:sota_comparison}.
Unless noted, the projector is kept frozen while the decoder is adapted, as in Sequential Training. The decoder is adapted with $\sigma_\text{dec} = 0.08$.

\begin{table}[t]
\centering
\small
\caption{\textbf{Projector architecture under decoder adaptation} (projector trained with $\sigma=0.06$; beam search $b=5$). ``Frozen'': projector frozen during decoder adaptation, as in Sequential Training. ``Fine-tuned'': pre-trained projector updated jointly with the decoder during adaptation. Val loss: language modeling loss on the validation split. Decoder is adapted with $\sigma_\text{dec} = 0.08$.}
\label{tab:supp_arch}
\resizebox{\columnwidth}{!}{%
\setlength{\tabcolsep}{5pt}
\begin{tabular}{l l c c}
\toprule
\textbf{Projector} & \textbf{Projector during adapt.} & \textbf{Val loss} & \textbf{CIDEr} \\
\midrule
None (identity) & -- & 2.059 & 96.0 \\
\midrule
Linear & Frozen & 2.045 & 94.2 \\
Linear & Fine-tuned & 2.036 & 94.8 \\
Linear + LayerNorm & Frozen & 2.043 & 95.0 \\
Linear + LayerNorm & Fine-tuned & 2.038 & 95.5 \\
\midrule
MLP, 2 layers (no residual) & Frozen & 1.999 & 99.5 \\
\midrule
Residual MLP, 1 block & Frozen & 1.996 & 99.0 \\
\rowcolor{gray!8}
Residual MLP, 2 blocks (default) & Frozen & 1.989 & 100.1 \\
Residual MLP, 2 blocks (default) & Fine-tuned & \textbf{1.962} & \textbf{102.4} \\
\bottomrule
\end{tabular}%
}
\end{table}

\paragraph{Results.}
Non-linear projectors clearly outperform linear ones: the 2-layer MLP and the residual MLPs reach $99.0$--$102.4$ CIDEr, while linear projectors stay at $94.2$--$95.5$ CIDEr.
Linear projectors do not even improve over the baseline without projector ($96.0$ CIDEr), indicating that mapping noisy or visual inputs back to the text distribution requires a non-linear map.
Among non-linear projectors, the default residual MLP with two blocks performs best ($+0.6$ and $+1.1$ CIDEr over the 2-layer MLP and the 1-block residual MLP), and also attains the lowest validation loss; updating the pre-trained projector jointly during decoder adaptation (``Fine-tuned'') further improves it to $102.4$ CIDEr ($1.962$ validation loss).
Overall, an explicit non-linear projector trained with the denoising objective improves over adapting the decoder alone on noisy text by $4.1$ CIDEr in this setting, consistent with the role of the projector discussed in Section~\ref{subsec:noise_bridging}.

\section{Qualitative Examples}
\label{sec:supp_qualitative}

\begin{figure*}[t]
\centering
\small
\begin{tabular}{@{}p{0.315\textwidth}@{\hspace{0.025\textwidth}}p{0.315\textwidth}@{\hspace{0.025\textwidth}}p{0.315\textwidth}@{}}
\begin{minipage}[t]{\linewidth}
\centering
\includegraphics[height=2.6cm]{images/qualitative/374369.jpg}\\[3pt]
\begin{flushleft}\fontsize{6}{7.2}\selectfont
\textbf{GT:} A person standing in snow wearing a snow suit and skis.\\
\textbf{DeCap:} a person on skis standing in the snow on a ski slope\\
\textbf{Diffusion Bridge:} A person riding skis down a snow covered slope.\\
\textbf{Frozen Decoder:} a person in a ski jacket standing on some snow skis\\
\textbf{Joint Training:} a man riding skis down a snow covered slope\\
\textbf{Sequential Training:} a person standing on skis in the snow
\end{flushleft}
\end{minipage}
&
\begin{minipage}[t]{\linewidth}
\centering
\includegraphics[height=2.6cm]{images/qualitative/022371.jpg}\\[3pt]
\begin{flushleft}\fontsize{6}{7.2}\selectfont
\textbf{GT:} A man in shirt and tie at desk with laptop.\\
\textbf{DeCap:} a man sitting at a desk using a laptop computer\\
\textbf{Diffusion Bridge:} A man sitting at a desk working on a laptop.\\
\textbf{Frozen Decoder:} a man sitting at a desk with a computer on his tie\\
\textbf{Joint Training:} a man sitting at a desk in front of a laptop computer\\
\textbf{Sequential Training:} a man sitting at a desk in front of a computer
\end{flushleft}
\end{minipage}
&
\begin{minipage}[t]{\linewidth}
\centering
\includegraphics[height=2.6cm]{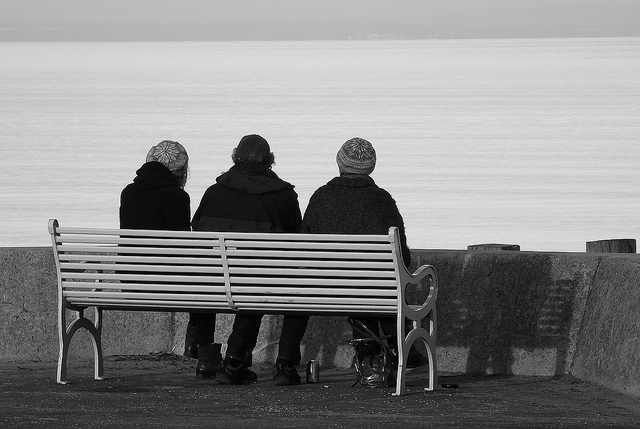}\\[3pt]
\begin{flushleft}\fontsize{6}{7.2}\selectfont
\textbf{GT:} Three people sit on a bench looking out over the water.\\
\textbf{DeCap:} four people sitting on a bench looking out towards the ocean\\
\textbf{Diffusion Bridge:} A couple of people sitting on a bench next to the ocean.\\
\textbf{Frozen Decoder:} a group of people sitting on a bench overlooking the water\\
\textbf{Joint Training:} three people sitting on a bench looking at the ocean\\
\textbf{Sequential Training:} three people sitting on a bench looking at the ocean
\end{flushleft}
\end{minipage}
\\[6pt]\midrule\\[-4pt]
\begin{minipage}[t]{\linewidth}
\centering
\includegraphics[height=2.6cm]{images/qualitative/209917.jpg}\\[3pt]
\begin{flushleft}\fontsize{6}{7.2}\selectfont
\textbf{GT:} A woman standing on a tennis court holding a racket.\\
\textbf{DeCap:} a woman tennis player in a tennis court about to swing\\
\textbf{Diffusion Bridge:} A woman holding a tennis racquet on a tennis court.\\
\textbf{Frozen Decoder:} a woman in a tennis outfit holding a racket\\
\textbf{Joint Training:} a woman holding a tennis racquet on a tennis court\\
\textbf{Sequential Training:} a woman holding a tennis racquet on a tennis court
\end{flushleft}
\end{minipage}
&
\begin{minipage}[t]{\linewidth}
\centering
\includegraphics[height=2.6cm]{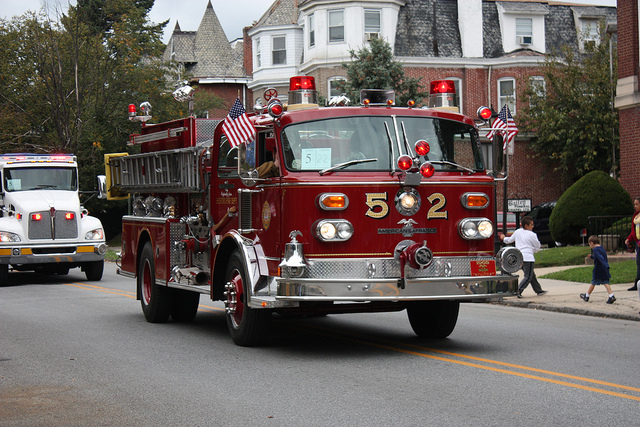}\\[3pt]
\begin{flushleft}\fontsize{6}{7.2}\selectfont
\textbf{GT:} A red fire truck driving down a street.\\
\textbf{DeCap:} a fire truck is traveling down a street with fire engine\\
\textbf{Diffusion Bridge:} A fire truck is parked on the side of the street.\\
\textbf{Frozen Decoder:} a fire truck with fire engine parked on a street\\
\textbf{Joint Training:} a fire truck is parked on the side of the road\\
\textbf{Sequential Training:} a fire truck is parked on the side of the road
\end{flushleft}
\end{minipage}
&
\begin{minipage}[t]{\linewidth}
\centering
\includegraphics[height=2.6cm]{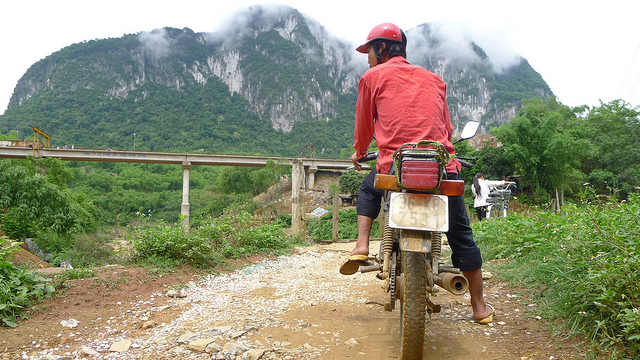}\\[3pt]
\begin{flushleft}\fontsize{6}{7.2}\selectfont
\textbf{GT:} A man with a red helmet on a small moped on a dirt road.\\
\textbf{DeCap:} a man riding a motorcycle on the side of a road\\
\textbf{Diffusion Bridge:} A man riding a motorcycle on a dirt road.\\
\textbf{Frozen Decoder:} a man riding a motorcycle on the side of a dirt road\\
\textbf{Joint Training:} a man riding a motorcycle down a dirt road\\
\textbf{Sequential Training:} a man riding a motorcycle down a dirt road
\end{flushleft}
\end{minipage}
\\[6pt]\midrule\\[-4pt]
\begin{minipage}[t]{\linewidth}
\centering
\includegraphics[height=2.6cm]{images/qualitative/060623.jpg}\\[3pt]
\begin{flushleft}\fontsize{6}{7.2}\selectfont
\textbf{GT:} A young girl inhales with the intent of blowing out a candle.\\
\textbf{DeCap:} a young girl eating a piece of cake with a girl in front of her\\
\textbf{Diffusion Bridge:} A little girl sitting at a table with a cake.\\
\textbf{Frozen Decoder:} a young girl blowing out candles on a cake with a small girl\\
\textbf{Joint Training:} a little girl sitting in front of a birthday cake\\
\textbf{Sequential Training:} a young girl is blowing out candles on her birthday cake
\end{flushleft}
\end{minipage}
&
\begin{minipage}[t]{\linewidth}
\centering
\includegraphics[height=2.6cm]{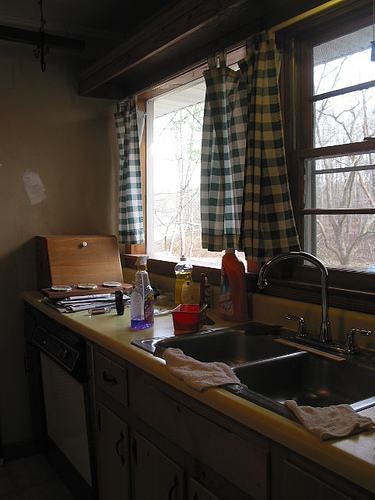}\\[3pt]
\begin{flushleft}\fontsize{6}{7.2}\selectfont
\textbf{GT:} A kitchen is shown with a variety of items on the counters.\\
\textbf{DeCap:} a kitchen with a stove, microwave and sink in it\\
\textbf{Diffusion Bridge:} A kitchen with a stove and a sink.\\
\textbf{Frozen Decoder:} a kitchen with a sink and stove in a kitchen\\
\textbf{Joint Training:} a kitchen with a stove, sink, and refrigerator\\
\textbf{Sequential Training:} a kitchen with a stove, sink, and microwave
\end{flushleft}
\end{minipage}
&
\begin{minipage}[t]{\linewidth}
\centering
\includegraphics[height=2.6cm]{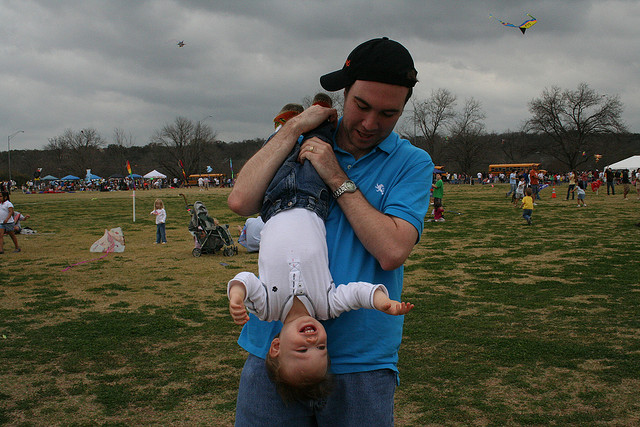}\\[3pt]
\begin{flushleft}\fontsize{6}{7.2}\selectfont
\textbf{GT:} A father holding his little child upside down.\\
\textbf{DeCap:} a man holding a child to fly a kite\\
\textbf{Diffusion Bridge:} A man and a little girl flying a kite.\\
\textbf{Frozen Decoder:} a man holding a child with a little girl near a kite\\
\textbf{Joint Training:} a man and a child are holding a kite\\
\textbf{Sequential Training:} a man holding a child while standing next to a child
\end{flushleft}
\end{minipage}
\end{tabular}
\caption{\textbf{Qualitative Zero-Shot Captioning Examples on the MS-COCO Karpathy Test Split.} Each panel shows a test image, a human ground-truth caption (\textbf{GT}), baselines \textbf{DeCap}~\cite{li2023decap} and \textbf{Diffusion Bridge}~\cite{lee2025diffusionbridge} ($M=600$, $S=5$), and predictions from our \textbf{Frozen Decoder} ($\sigma=0.08$, $b=1$), \textbf{Joint Training} ($b=5$), and \textbf{Sequential Training} ($b=5$). AlignCap (Sequential Training) achieves accurate object counts and fine-grained action grounding (e.g., \textit{``three people''} vs.\ \textit{``four people''} in DeCap and \textit{``a couple''} in Diffusion Bridge; \textit{``blowing out candles''} vs.\ \textit{``eating a piece of cake''} in DeCap and \textit{``sitting at a table''} in Diffusion Bridge), while unusual poses (bottom-right, father holding child upside down) remain challenging across all zero-shot methods.}
\label{fig:supp_qualitative_examples}
\end{figure*}

Figure~\ref{fig:supp_qualitative_examples} shows representative MS-COCO Karpathy test images together with a human ground-truth reference (\textbf{GT}), two representative baselines---\textbf{DeCap}~\cite{li2023decap} (memory-bank retrieval) and \textbf{Diffusion Bridge}~\cite{lee2025diffusionbridge} ($M=600$, $S=5$)---and captions generated by our three main-paper configurations: \textbf{Frozen Decoder} ($\sigma=0.08$, Pure-Text DAE), \textbf{AlignCap (Joint Training)}, and \textbf{AlignCap (Sequential Training)}.

\textbf{AlignCap (Sequential Training)} more reliably preserves exact object counts and fine-grained actions---for instance, predicting \textit{``three people''} (top-right, vs.\ \textit{``four people''} in DeCap and \textit{``a couple of people''} in Diffusion Bridge), \textit{``blowing out candles''} (bottom-left, vs.\ \textit{``eating a piece of cake''} in DeCap and \textit{``sitting at a table''} in Diffusion Bridge), and \textit{``standing on skis''} (top-left, vs.\ \textit{``riding skis''} in Diffusion Bridge).
Decoder adaptation also eliminates the phrasing repetitions and binding errors (e.g., \textit{``computer on his tie''} $\to$ \textit{``in front of a computer''}; \textit{``fire truck with fire engine''} $\to$ \textit{``fire truck''}; \textit{``kitchen \dots in a kitchen''} $\to$ \textit{``kitchen with a stove, sink, and microwave''}).

\section*{LLM Usage Statement}
Addendum to the main paper's LLM Usage Statement: Gemini was used for writing and coding, related-work search, and reviewer-style feedback on drafts. Separately, the open-weights model Qwen/Qwen3.5-9B was used solely as an evaluated experimental baseline to generate synthetic caption groups in Section E.1 (not as part of AlignCap).

\end{document}